\documentclass[11pt]{article}

\usepackage[utf8]{inputenc}
\usepackage[T1]{fontenc}
\usepackage{lmodern}
\usepackage{microtype}
\usepackage[a4paper, margin=1in]{geometry}
\usepackage{amsmath, amssymb, amsthm, mathtools}
\usepackage{graphicx}
\usepackage{booktabs}
\usepackage{multirow}
\usepackage{caption}
\usepackage{placeins}
\usepackage{natbib}
\usepackage[colorlinks, allcolors=blue]{hyperref}
\usepackage[capitalize, noabbrev]{cleveref}

\theoremstyle{plain}

\theoremstyle{definition}

\title{Higher-order Lie group solvers for protein backbone generative models}
\author{Barbora Barancikova \qquad Cristopher Salvi \\ Imperial College London}
\date{}

\begin{document}

\maketitle

\begin{abstract}
Samples from flow matching models of protein backbones are obtained by evaluating a large network repeatedly along the solution of an ODE on a Lie group.
In Euclidean diffusion and flow matching models, higher-order solvers are widely used to reduce the number of network evaluations.
Motivated by this, we study higher-order Lie group solvers for pretrained backbone models, namely Runge--Kutta--Munthe-Kaas methods, two new exponential versions of them, and Lie group Adams--Bashforth methods.
We measure the per-sample convergence of these solvers on five pretrained models.
A higher-order solver is however only useful in practice if it also reaches the distribution of converged samples with fewer function evaluations, which we measure with FrameSig-MMD.
We study each solver on the ODE as trained and under inference annealing of the rotations, the inference-time modification which these models currently need to reach a competitive designability, at the cost of skewing the sampled distribution towards fewer and more regular backbone shapes.
On the ODE as trained, the best of the Adams--Bashforth and exponential methods match converged samples in distribution with typically several times fewer evaluations than first-order Lie--Euler steps on the same ODE.
Under inference annealing, the ODE is harder to integrate accurately for every method, and the advantage is smaller on most models.
Multistep and exponential Lie group solvers therefore bring a sampling speed-up similar to the one observed for Euclidean diffusion models, though it is likely to be most beneficial upon the natural reduction or elimination of inference-time modifications as backbone models improve.
\end{abstract}

\section{Introduction}\label{sec:solver_intro}

Flow matching models of protein backbones such as FoldFlow \citep{bose2023se, huguet2024sequence}, FrameFlow \citep{yim2023fast} and ReQFlow \citep{yue2025reqflow} describe each residue by a rotation and a translation, and generate a backbone of $N$ residues by integrating a learned vector field on the Lie group $\mathrm{SO}(3)^N\times\mathbb R^{3N}$.
Sampling means solving an ODE on a Lie group, which the default samplers do with first-order Lie--Euler steps and up to several hundred evaluations of the network per sample.
We propose higher-order Lie group solvers for sampling from these models, which reduce the number of evaluations of the vector field at inference time without any retraining.

Previously, sampling has been made faster by changing the model or its training \citep{yim2023fast, yue2025reqflow, chen2025flows, xie2025spid, woo2026riemannian, bai2026se}.
Other works reduce the number of steps of the sampler.
Genie 3 takes every tenth step of its reverse process \citep{lin2026fast}, Protenix-Mini removes the added noise from the sampler of a structure prediction model and samples in two steps \citep{gong2025protenix}, \citet{chen2025flows} change the step schedule of pretrained FoldFlow-OT and QFlow, BioEmu samples with a second-order scheme \citep{lewis2025scalable, karras2022elucidating}, and \citet{jagvaral2024unified} use a second-order Lie group Runge--Kutta method for diffusion models on $\mathrm{SO}(3)$.
Outside proteins, Heun and fourth-order Munthe-Kaas steps have been used to sample flow models of orientations and rigid poses \citep{zhang2026omni, enwerem2026equidexflow}, without a comparison with first-order steps.
Higher-order samplers that need no retraining have also been proposed for pretrained flow matching models of images and video \citep{tan2025stork, lin2026arex, roy2026cab}.
To our knowledge, however, higher-order Lie group solvers have been neither proposed nor compared for the pretrained flow matching models of backbone frames, whose default samplers take first-order Lie--Euler steps.

We apply the higher-order Lie group methods of \cref{sec:odes-lie-groups} and two exponential methods, which we propose in \cref{sec:exponential-methods}, to five pretrained flow matching models.
The exponential methods are similar to the exponential integrators used for Euclidean diffusion models \citep{lu2022dpm, zhang2022fast}, which integrate the linear part of the ODE exactly.
As is standard for ODE solvers, we first measure the error of each sample against the \emph{converged sample} from the same prior draw, i.e. a sample generated with enough steps to approximate the exact solution of the ODE.
A higher-order solver is however only useful in practice if its advantage is visible in how well the generated distribution approximates the data distribution at a low number of function evaluations.
To measure this, we use FrameSig-MMD \citep{barancikova2026signature}, a distributional metric for protein backbones which is unaffected by rotations and translations of a backbone and needs no pretrained network (\cref{sec:mmd}).
Here we simulate the data distribution by a set of converged samples from other prior draws, for reasons discussed in \cref{sec:solver-setup}.

In practice these models are sampled with inference annealing, which rescales the rotation part of the vector field at sampling time and changes the behaviour of the solvers considerably.
We therefore study each solver on both the trained and the annealed field of each model.
Inference annealing raises the designability of the samples, but it has been observed to reduce sample diversity and move the generated distribution away from that of real backbones \citep{lin2024out, geffner2025proteina, faltings2025protein, stark2025protcomposer}, towards fewer and more regular shapes \citep{barancikova2026signature}.
On the trained vector fields, the best higher-order solvers typically need several times fewer evaluations than Lie--Euler, while under inference annealing the advantage is smaller on most models.
The best higher-order solvers therefore speed up sampling from the trained vector fields, but their full benefit will only be available once backbone models generate designable samples without inference annealing.

\paragraph{Contributions} We propose the use of higher-order Lie group solvers for pretrained flow matching models of backbones, two of which are new exponential methods adapted from their Euclidean counterparts (\cref{sec:exponential-methods}).
We compare them with Lie--Euler on the trained and the annealed vector fields of five models, and measure their benefit by how fast the generated set converges in distribution, using FrameSig-MMD (\cref{sec:solver-experiments}).
We find that on most trained fields several higher-order methods need only a fraction of the function evaluations of Lie--Euler, and that for most models inference annealing reduces this advantage.
Code is available at \url{https://github.com/Barb0ra/framesig-mmd-lie-solvers}.

\section{Background}\label{sec:solver_background}

\subsection{Flow matching models of protein backbones}\label{sec:backbone_models}

A protein backbone is a chain of residues formed by nearly rigid triangles of three backbone atoms $\mathrm N$, $\mathrm C\alpha$ and $\mathrm C$.
Following \citet{jumper2021highly}, residue $i$ is described by a rotation $R_i\in\mathrm{SO}(3)$ and a translation $x_i\in\mathbb R^3$, the orientation of the triangle and the position of its $\mathrm C\alpha$ atom.
The state space of the models we study is $G=\mathrm{SO}(3)^N\times\mathbb R^{3N}$, the product Lie group of the rotations and the translations of the $N$ residues.
We refer to $G$ as the product group and write a backbone as $g=(R_1,x_1,\dots,R_N,x_N)\in G$.

\paragraph{Notation}
An element of the Lie algebra of $\mathrm{SO}(3)\times\mathbb R^3$ has coordinates $\xi=(\rho,\theta)\in\mathbb R^6$, with a translation $\rho$ and a rotation vector $\theta$.
We write $[\theta]_\times$ for the skew-symmetric matrix with $[\theta]_\times y=\theta\times y$ and $\phi=\|\theta\|$ for the rotation angle.
The hat map changes the representation of an element of the Lie algebra from these coordinates to $\xi^\wedge=([\theta]_\times,\rho)$, with inverse $(\cdot)^\vee$.
The exponential is $\exp(\xi)=(\exp(\theta),\rho)$, where $\exp(\theta)$ is the rotation by the angle $\phi$ about the axis $\theta/\phi$.
The logarithm $\log$ is its inverse on the rotations with an angle below $\pi$.
On $G$ these maps act on each residue separately.
The solvers also need the inverse $J_r(\theta)^{-1}$ of the right Jacobian of $\mathrm{SO}(3)$, which we recall in \cref{app:right-jacobian}, and we write $J_r(\xi)^{-1}$ for the map that applies $J_r(\theta)^{-1}$ to $\theta$ and leaves $\rho$ unchanged.

\paragraph{Flow matching}
Riemannian flow matching \citep{lipman2023flow, chen2023riemannian} trains a vector field that transports a prior distribution to the data distribution, with a geodesic as the path between a prior sample and a data sample.
On a Lie group with a bi-invariant metric, such as $\mathrm{SO}(3)$ or the direct product $\mathrm{SO}(3) \times \mathbb R^3$, the geodesics are the curves $g\exp(tX)$.
Let $g_0$ be a prior sample, placed at $t=0$, and $g_1$ a data sample, placed at $t=1$.
This is the flow matching time convention, used by FrameFlow \citep{yim2023fast}, while FrameDiff and the FoldFlow models place the data at $t=0$ \citep{yim2023se, bose2023se, huguet2024sequence}.
We use this convention throughout, and pass each network the time in the convention it was trained with.
The geodesic interpolation between $g_0$ and $g_1$ is therefore the exponential interpolation
\[
    g_t = g_0 \exp\!\big(t \log(g_0^{-1} g_1)\big),
\]
and the conditional field, written in left-trivialised form, is $\log(g^{-1} g_1)/(1-t)$, which equals the constant left-trivialised velocity $\log(g_0^{-1} g_1)$ along the whole path.
On $\mathrm{SO}(3)$ the exponential and logarithm have closed forms, so the target is efficient to compute and training stays simulation-free \citep{bose2023se, yim2023fast}.

The network is trained to predict the data sample from a point of this path.
We write $\hat R_i$ and $\hat x_i$ for the rotation and the position of residue $i$ that it predicts.
Under the prior, each rotation is uniform on $\mathrm{SO}(3)$ or follows an isotropic Gaussian distribution.
Each translation is drawn from a standard Gaussian.
The centre of mass of the backbone is then moved to the origin.
A backbone is generated by drawing $g$ from the prior at $t=0$ and solving, up to a $t<1$ close to $1$, the ODE
\[
    \dot R_i
    =
    R_i\Bigl[\tfrac1{1-t}\log\bigl(R_i^{-1}\hat R_i\bigr)\Bigr]_\times,
    \qquad
    \dot x_i
    =
    \tfrac1{1-t}\bigl(\hat x_i - x_i\bigr),
\]
where the dot is the derivative with respect to $t$.
We call its right-hand side the \emph{trained field}.

\paragraph{Inference annealing}
In practice, the samplers of these models replace the factor $1/(1-t)$ of the rotation equation by the constant $10$ and keep the translation equation \citep{bose2023se, yim2023fast, huguet2024sequence, yue2025reqflow},
\[
    \dot R_i
    =
    R_i\Bigl[10\log\bigl(R_i^{-1}\hat R_i\bigr)\Bigr]_\times,
    \qquad
    \dot x_i
    =
    \tfrac1{1-t}\bigl(\hat x_i - x_i\bigr).
\]
This is called inference annealing, and we call the right-hand side of this ODE the \emph{annealed field}.
Inference annealing greatly increases the share of the generated backbones that are \emph{designable}, which means that at least one of eight sequences proposed for the backbone by ProteinMPNN \citep{dauparas2022robust} is predicted by ESMFold \citep{lin2023evolutionary} to fold into a structure whose $\mathrm C\alpha$ RMSD to the backbone is below $2\,\text{\AA}$.
It also moves the generated distribution further from that of real backbones \citep{barancikova2026signature}.

\paragraph{Models}
We use five pretrained models.
FoldFlow-Base and FoldFlow-OT \citep{bose2023se} differ in how data and prior samples are paired during training, independently in FoldFlow-Base and by Riemannian optimal transport in FoldFlow-OT.
FoldFlow-2 \citep{huguet2024sequence} also takes the amino acid sequence as an input, encoded by a pretrained protein language model.
The sequence is masked when generating unconditionally.
FrameFlow \citep{yim2023fast} is the flow matching version of the diffusion model FrameDiff \citep{yim2023se}.
ReQFlow \citep{yue2025reqflow} is obtained by rectifying \citep{liu2022flow} the model QFlow, which represents rotations by unit quaternions.
Since ReQFlow is trained on annealed samples of QFlow, we take the field of QFlow as its trained field.
All of them are trained on real world protein backbones from the Protein Data Bank (PDB).

\subsection{Differential equations on Lie groups}
\label{sec:odes-lie-groups}

On a matrix Lie group $G$ with Lie algebra $\mathfrak g$, a time-dependent vector field is given by its left-trivialised value $v(t,g)$ at time $t$ and position $g$, written in the coordinates of $\mathfrak g$.
An ODE on $G$ then has the form
\[
    \dot g(t) = (L_{g(t)})_*\, v\bigl(t, g(t)\bigr)^\wedge,
\]
with $(\cdot)^\wedge$ the hat map and $(L_g)_*$ the differential of left translation by $g$, which for a matrix group is multiplication by $g$ from the left.
The solution is an integral curve of a time-dependent vector field, and it stays on $G$ since its velocity is tangent to $G$ at every time.
On the product group of \cref{sec:backbone_models}, with $v=(v_1,\dots,v_N)$ and $v_i=(\rho_i,\theta_i)$, the rotation $R_i$ of the $i$th residue moves as
\[
    \dot R_i(t) = R_i(t)\,\theta_i\bigl(t, g(t)\bigr)^\wedge,
\]
while its translation moves with velocity $\rho_i\bigl(t,g(t)\bigr)$.
On $\mathrm{SE}(3)^N$ the translation would move with velocity $R_i\rho_i$ instead.

Fix a step starting at time $t_n$ with state $g_n$, and parametrise the local evolution by the exponential,
\[
g(t_n+s)=g_n\exp(\sigma(s)),
\qquad
\sigma(s)\in \mathbb{R}^{6N},
\qquad
\sigma(0)=0.
\]
Substituting this local form into the ODE and using the derivative of $\exp$ from \cref{app:right-jacobian} results in an ODE for $\sigma$ in the Lie algebra,
\[
    \dot\sigma(s)
    =
    \mathrm{dexp}^{-1}_{-\sigma(s)^\wedge}
    \Bigl(
        v\bigl(t_n + s,\; g_n\exp(\sigma(s))\bigr)^\wedge
    \Bigr)^{\vee},
    \qquad \sigma(0) = 0.
\]
This is the left-trivialised form of \citet[Lemma 3.1]{iserles2000lie}.
On the product group, with $J_r(\xi)^{-1}$ of \cref{sec:backbone_models} applied to each residue, the same equation becomes
\[
\dot\sigma(s)
=
J_r\bigl(\sigma(s)\bigr)^{-1}
\,v\bigl(t_n+s,\;g_n\exp(\sigma(s))\bigr).
\]

$\sigma$ lives in the Lie algebra, which is a vector space, so any classical one-step or multistep method can integrate this equation.
The point $g_n\exp(\sigma)$ then lies on $G$ for every value of $\sigma$.
The equation for $\sigma$ is defined only while $\mathrm{dexp}_{-\sigma(s)^\wedge}$ is invertible, which on $\mathrm{SO}(3)$ and on the product group fails once the rotation angle of $\sigma$ reaches a full turn, so a step cannot be arbitrarily long.

A Runge--Kutta method of \cref{app:ode-solvers} with step size $h$, applied to this equation from $\sigma(0)=0$ over one step, gives the Runge--Kutta--Munthe-Kaas (RKMK) methods \citep{munthe1998runge, munthe1999high},
\[
    \Xi^i := h\sum_{j<i} a_{ij}k^j,
    \qquad
    k^i := J_r\bigl(\Xi^i\bigr)^{-1}\,v\bigl(t_n+c_ih,\;g_n\exp(\Xi^i)\bigr),
    \qquad
    g_{n+1} = g_n\exp\Bigl(h\sum_{i=1}^s b_ik^i\Bigr).
\]
With the one-stage tableau this is the geodesic Euler step $g_{n+1}=g_n\exp\bigl(h\,v(t_n,g_n)\bigr)$, which we call Lie--Euler, and with the tableaux of Heun's method and of the classical fourth-order method \citep{hairer1993solving} we write RKMK-2 and RKMK-4.
A multistep method reuses evaluations from earlier steps, each computed at its own point of the group, so \citet{faltinsen2001multistep} first express them in the coordinates at $g_n$,
\[
    u^j := \log\bigl(g_n^{-1}g_{n-j}\bigr),
    \qquad
    k^j := J_r\bigl(u^j\bigr)^{-1}\,v\bigl(t_{n-j},\,g_{n-j}\bigr),
    \qquad j=0,\dots,k-1.
\]
The $k$-step Lie Adams--Bashforth method is then $g_{n+1}=g_n\exp\bigl(h\sum_{j=0}^{k-1}\gamma_jk^j\bigr)$, with the weights $\gamma_j$ of the explicit Adams method of \cref{app:ode-solvers}, and we write AB2 and AB3 for $k=2$ and $k=3$.
Sampling runs in the direction of increasing $t$, so a step of size $h$ goes from $t_n$ to $t_{n+1}=t_n+h$ and the field is evaluated at $t_n+c_ih$, as these methods are stated in the literature.

\subsection{FrameSig-MMD}\label{sec:mmd}

We compare sets of backbones with FrameSig-MMD, the distributional metric of \citet{barancikova2026signature}.
It turns each backbone into a path in $\mathrm{SE}(3)$ whose steps are the rigid motions from one residue to the next, and compares two sets of such paths with a signature kernel \citep{kiraly2019kernels, salvi2021signature} for paths in a Lie group \citep{lee2020path}, through the maximum mean discrepancy (MMD) \citep{gretton2008kernel}.
We use the kernel with the settings of \citet{barancikova2026signature} and compute it with the library pySigLib \citep{shmelev2025pysiglib}.
As real backbones we use the 529 PDB chains of that paper, which have 80 to 120 residues, and refer to them as the \emph{PDB backbones}.
The kernel centres and scales each path with constants estimated once from a separate set of real backbones, the \emph{calibration backbones}.
Following \citet{barancikova2026signature}, these are 102 PDB chains which pass the same filters as the PDB backbones but were released later, after 20 July 2023, so the two sets share no chain.

Signatures and signature kernels, on which FrameSig-MMD is built, are recalled briefly in \cref{app:signatures}, and the construction of FrameSig-MMD is given in full in \citet{barancikova2026signature}.
\section{Self-conditioning}\label{sec:self-conditioning}

Before we can apply a higher-order method to these models, we need to address their use of self-conditioning.
With self-conditioning \citep{yim2023se, watson2023de}, the network receives its own prediction of the denoised backbone from the previous step as an additional input.
A step of the default sampler then depends on the previous prediction as well as on the current state, so the sampler is no longer a discretisation of an ODE.
We write the prediction as $\hat g=f_\theta(t,g,s)$ with the \emph{self-conditioning input} $s$, so that the default samplers of all five models use $\hat g_n = f_\theta\bigl(t_n,\,g_n,\,\hat g_{n-1}\bigr)$.
During training, $s$ is either zero or the network's own prediction at the same state, $f_\theta(t,g,0)$.
Since a higher-order method needs a well-defined ODE, we use the latter at every evaluation, so that the trained field is
\[
    v(t,g)
    =
    \frac1{1-t}\log\Bigl(g^{-1}f_\theta\bigl(t,\,g,\,f_\theta(t,g,0)\bigr)\Bigr),
\]
at the cost of two network calls per evaluation of the field.

To see how this choice changes the generated backbones, \cref{tab:solver-sc} compares the sets generated with the two inputs, at the step counts of the default samplers, which are 50 for the FoldFlow models, 100 for FrameFlow and 500 for ReQFlow and QFlow.
For FoldFlow-2 and FoldFlow-OT, and on the trained field of FrameFlow, the set generated with the input at the current state is closer to the PDB backbones, while for FoldFlow-Base it is further from them.
The designable share is almost unchanged on the annealed fields.
On the trained fields it falls clearly only for QFlow, from 0.32 to 0.06, although its FrameSig-MMD to the PDB backbones does not change.
With 50 chains, the smaller differences in the designable share, including that of FoldFlow-Base, are within sampling noise.
We use the input at the current state throughout this paper, since it is the one that defines an ODE, and compare every method with Lie--Euler on this same ODE.

\begin{table}[t]
    \caption{Effect of the self-conditioning input on the designable share and on the FrameSig-MMD to the PDB backbones, for each model with the input from the previous step, as in the default samplers, and at the current state, on the annealed and on the trained field.
    The sets have 50 chains of 100 residues each.
    For comparison, 50 randomly chosen PDB backbones have a FrameSig-MMD of $-0.003$ to $0.004$ to the remaining 479 (5th and 95th percentiles over random choices).}
    \label{tab:solver-sc}
    \centering
    \small
    \begin{tabular}{llrrrr}
        \toprule
        & & \multicolumn{4}{c}{Self-conditioning input} \\
        \cmidrule(lr){3-6}
        & & \multicolumn{2}{c}{previous} & \multicolumn{2}{c}{current} \\
        \cmidrule(lr){3-4}\cmidrule(lr){5-6}
        Model & Field & Designable & FrameSig-MMD & Designable & FrameSig-MMD \\
        \midrule
        FoldFlow-2 & annealed & 0.96 & 0.282 & 0.96 & 0.227 \\
         & trained & 0.20 & 0.166 & 0.18 & 0.102 \\
        FoldFlow-OT & annealed & 1.00 & 0.407 & 1.00 & 0.373 \\
         & trained & 0.28 & 0.115 & 0.26 & 0.092 \\
        FoldFlow-Base & annealed & 1.00 & 0.378 & 0.98 & 0.472 \\
         & trained & 0.24 & 0.093 & 0.14 & 0.150 \\
        FrameFlow & annealed & 0.88 & 0.075 & 0.86 & 0.085 \\
         & trained & 0.02 & 0.065 & 0.00 & 0.032 \\
        ReQFlow & annealed & 0.98 & 0.172 & 0.98 & 0.165 \\
        QFlow & trained & 0.32 & 0.035 & 0.06 & 0.031 \\
        \bottomrule
    \end{tabular}
\end{table}

\section{Exponential methods}\label{sec:exponential-methods}

Besides Lie--Euler, RKMK-2, RKMK-4, AB2 and AB3 of \cref{sec:odes-lie-groups}, we compare two exponential methods.
We construct them here by adapting the exponential integrators used for Euclidean diffusion models (\cref{app:ode-solvers}) to the product group.
As recalled in \cref{app:ode-solvers}, diffusion solvers are usually set up to integrate the linear part of the ODE exactly.
The ODE of a flow matching model on $\mathrm{SO}(3)^N\times\mathbb R^{3N}$ has a linear part too, although it is usually not written in this form.
For Euclidean flow matching models, related ideas appear in Flow-DPM-Solver, which integrates the linear part exactly after rewriting the velocity as a data prediction \citep{xie2024sana}, in AREX, which integrates an affine part of the velocity field exactly \citep{lin2026arex}, and in CAB, which removes the linear drift of the ODE by a change of coordinates \citep{roy2026cab}.
RKMK-2 and RKMK-4 do not integrate this part exactly, and as we will see in \cref{sec:solver-sets}, on most of the trained fields they need more function evaluations than Lie--Euler to reach the converged samples.
Throughout this section $\exp$, $\log$ and $J_r$ are those of the product group of \cref{sec:backbone_models}.

The network predicts the denoised backbone $\hat g(t,g)$ from the current state $g$, and the trained vector field is
\[
    v(t,g)
    =
    \frac1{1-t}\log\bigl(g^{-1}\hat g(t,g)\bigr).
\]
Writing the state within the step from $t_n$ to $t_{n+1}$ as $g=g_n\exp(\sigma)$, where $g_n$ is the state at $t_n$ and $\sigma$ is in the Lie algebra, as in \cref{sec:odes-lie-groups}, the ODE becomes
\[
    \dot\sigma
    =
    \frac1{1-t}\bigl(-\sigma + F\bigr),
    \qquad
    F
    :=
    \sigma
    +
    J_r(\sigma)^{-1}
    \log\bigl(\exp(-\sigma)\,g_n^{-1}\hat g\bigr),
\]
where $F$ depends on the network through the prediction $\hat g$ at the state $g_n\exp(\sigma)$.
In the time variable $u=-\log(1-t)$, the ODE is $d\sigma/du=-\sigma+F$, and the step runs from $u_n=-\log(1-t_n)$ to $u_{n+1}=-\log(1-t_{n+1})$, with length $H_n=u_{n+1}-u_n$.
Since $\sigma(u_n)=0$, the variation of constants formula results in
\[
    \sigma(u_{n+1})
    =
    \int_{u_n}^{u_{n+1}} e^{-(u_{n+1}-u)}F\bigl(u,\sigma(u)\bigr)\,du .
\]
The right-hand side depends on the unknown solution $\sigma(u)$, so this integral cannot be evaluated directly.
Under inference annealing the rotation part of the field is $10\log\bigl(R^{-1}\hat R\bigr)$ for a residue rotation $R$ and its prediction $\hat R$.
For the rotations the time variable is then $u=10t$, so that $H_n=10(t_{n+1}-t_n)$, while the translations keep the one above, and each part is integrated in its own time variable.

An exponential integrator replaces $F\bigl(u,\sigma(u)\bigr)$ in this integral by a polynomial that interpolates $F$ at the points of the step where the network is evaluated, and integrates the polynomial exactly \citep{hochbruck2010exponential}.
Approximating $F\bigl(u,\sigma(u)\bigr)$ by its value $F(u_n,0)=\log\bigl(g_n^{-1}\hat g_n\bigr)$ at the start of the step, where $\hat g_n$ is the prediction at $t_n$ and $g_n$, results in the step
\[
    g_{n+1}
    =
    g_n\exp\Bigl(
        \bigl(1-e^{-H_n}\bigr)
        \log\bigl(g_n^{-1}\hat g_n\bigr)
    \Bigr).
\]
On the trained field $1-e^{-H_n}=(t_{n+1}-t_n)/(1-t_n)$, so this is the Lie--Euler step, and Lie--Euler already integrates the linear part exactly.
Under inference annealing this holds for the translations only, since the Lie--Euler step moves a rotation by the fraction $10(t_{n+1}-t_n)$ of the way to its prediction and the step above by $1-e^{-10(t_{n+1}-t_n)}$.

We call the second-order method of \citet{cox2002exponential}, applied along geodesics, \emph{exponential RKMK-2}.
Let $g'$ be the result of the step above and $\hat g'$ the prediction at $t_{n+1}$ and $g'$.
The method takes the same step as above, but towards the combined prediction
\[
    g_d
    =
    \hat g_n\exp\bigl(w\,\log(\hat g_n^{-1}\hat g')\bigr),
    \qquad
    w
    =
    \frac{H_n-1+e^{-H_n}}{H_n\bigl(1-e^{-H_n}\bigr)},
\]
instead of $\hat g_n$:
\[
    g_{n+1}
    =
    g_n\exp\Bigl(
        \bigl(1-e^{-H_n}\bigr)
        \log\bigl(g_n^{-1}g_d\bigr)
    \Bigr).
\]
The weight $w$ is the one with which the step integrates exactly, in Euclidean space, a prediction that moves linearly in $u$ from $\hat g_n$ to $\hat g'$.

We call the method ETD4RK of \citet{cox2002exponential}, applied to the ODE for $\sigma$, \emph{exponential RKMK-4}.
It evaluates $F$ four times, at $\sigma=0$ and at
\begin{gather*}
    \sigma_a = \bigl(1-e^{-H_n/2}\bigr)F_n,
    \qquad
    \sigma_b = \bigl(1-e^{-H_n/2}\bigr)F_a,
    \\
    \sigma_c = e^{-H_n/2}\sigma_a + \bigl(1-e^{-H_n/2}\bigr)\bigl(2F_b-F_n\bigr),
\end{gather*}
where $F_n$ is the value at $\sigma=0$ and $u=u_n$, $F_a$ and $F_b$ are the values at $\sigma_a$ and $\sigma_b$ with $u=u_n+H_n/2$, and $F_c$ is the value at $\sigma_c$ with $u=u_{n+1}$.
The step is $g_{n+1}=g_n\exp(\sigma(u_{n+1}))$ with
\begin{gather*}
    \sigma(u_{n+1})
    =
    H_n\Bigl[
        (\varphi_1-3\varphi_2+4\varphi_3)\,F_n
        +(2\varphi_2-4\varphi_3)\,(F_a+F_b)
        +(4\varphi_3-\varphi_2)\,F_c
    \Bigr],
    \\
    \varphi_k
    :=
    \int_0^1 e^{-H_n(1-r)}\frac{r^{k-1}}{(k-1)!}\,dr,
\end{gather*}
which integrates exactly the quadratic through the values of $F$ at the start, the midpoint and the end of the step.

We do not prove the orders of these two methods and leave this for future work.
In \cref{sec:solver-order} we check them numerically on a test field.

\paragraph{Exponential RKMK-4 under inference annealing}
The weights above assume that $F_a$ and $F_b$ are evaluated at the midpoint of the step.
Under inference annealing the rotations and the translations have different time variables, so their midpoints fall at different times $t$, while the network is evaluated at a single time.
We evaluate at the midpoint of the translations' time variable, $u=(u_n+u_{n+1})/2$, which is $t=1-\sqrt{(1-t_n)(1-t_{n+1})}$.
In the time variable of each part, this time lies at the fraction $\nu=(u-u_n)/(u_{n+1}-u_n)$ of its step.
For the translations this is $\nu=\tfrac12$, and for the rotations, whose time variable is $u=10t$,
\[
    \nu
    =
    \frac{10(t-t_n)}{10t_{n+1}-10t_n}
    =
    \frac{(1-t_n)-\sqrt{(1-t_n)(1-t_{n+1})}}{t_{n+1}-t_n}.
\]
For a part with fraction $\nu$ and step length $H_n$ in its time variable, the three points are
\begin{gather*}
    \sigma_a = \bigl(1-e^{-\nu H_n}\bigr)F_n,
    \qquad
    \sigma_b = \bigl(1-e^{-\nu H_n}\bigr)F_a,
    \\
    \sigma_c
    =
    e^{-(1-\nu)H_n}\sigma_a
    +
    \frac{1-e^{-(1-\nu)H_n}}{1-\nu}
    \Bigl[\Bigl(1-\frac{1}{2\nu}-\nu \Bigr)F_n+\frac{1}{2\nu}F_b\Bigr],
\end{gather*}
and the step is
\begin{gather*}
    \sigma(u_{n+1})
    =
    H_n\Bigl[
        b_0F_n+\tfrac12 b_m(F_a+F_b)+b_1F_c
    \Bigr],
    \\
    b_0=\frac{2\varphi_3-(1+\nu)\varphi_2+\nu \varphi_1}{\nu},
    \qquad
    b_m=\frac{\varphi_2-2\varphi_3}{\nu(1-\nu)},
    \qquad
    b_1=\frac{2\varphi_3-\nu \varphi_2}{1-\nu}.
\end{gather*}
These are the weights of the quadratic through the values of $F$ at the fractions $0$, $\nu$ and $1$ of the step, and for $\nu=\tfrac12$ they reduce to those above.

\section{Experiments}\label{sec:solver-experiments}

\subsection{Setup}\label{sec:solver-setup}

We use FoldFlow-Base, FoldFlow-OT, FoldFlow-2, FrameFlow and ReQFlow, and study each of them on its trained field and on its annealed field.
As in \citet{barancikova2026signature}, the trained field of ReQFlow is that of QFlow, the model it was rectified from.
For every field we generate sets of 256 chains of 100 residues, with all methods starting from the same prior draws.
Each method integrates the ODE on a uniform grid from $t=0$ to $t=0.99$, since the field is not defined at $t=1$.
The sample is the prediction of the network at the final state, which costs one further function evaluation for every method and is not counted in the NFE.
We count one evaluation of the field, i.e. two network calls, as one function evaluation.
We run every method with budgets of 4, 8, 12, 16, 24, 48, 96 and 192 function evaluations (NFE), where a method takes the largest number of steps that fits within the budget.
AB2 starts with one Lie--Euler step, and AB3 with one RKMK-2 step and one AB2 step.

As the converged samples of a field, which approximate the exact solution of its ODE, we take the samples of Lie--Euler with 400 NFE from 1536 prior draws.
We measure the error of a single sample by the C$\alpha$ RMSD, without superposition, to the converged sample from the same prior draw.
On the annealed fields Lie--Euler with 400 NFE has not yet converged for single samples, so there we measure this error against RKMK-4 with 1080 NFE instead.
As a distribution, RKMK-4 with 1080 NFE is as close to the converged samples as another converged set on every annealed field, so we keep the converged samples as the reference for the FrameSig-MMD.

To assess the effect of a method on the generated distribution, we would ideally compare its set with the PDB backbones.
However, the distributions generated by these models still differ substantially from that of the PDB backbones \citep{barancikova2026signature}, and the differences between the methods are much smaller than this distance.
From 48 NFE on, the set of every method is closer to the converged samples (\cref{fig:solver-mmd}) than any set generated from a trained field is to the PDB backbones \citep{barancikova2026signature}.
We therefore measure the error of a set by its FrameSig-MMD to the converged samples of the same field.
We take the converged samples from other prior draws than those of the set, so that the two sets are independent, as a generated set and the real backbones are.
We split the other 1280 prior draws of the converged samples into five blocks of 256.
For each set we compute the FrameSig-MMD to each of the five blocks, and report the mean with its 95\,\% interval over the blocks.
The dashed line and the grey band of the figures are this mean and interval when the set is the first 256 converged samples, compared with the same five blocks.
A method reaches the band when its interval overlaps it.
\Cref{appendix:solver_measures} also reports the FrameSig-MMD to the converged samples from the same prior draws and the Protein FID \citep{faltings2025protein}.

\subsection{Order on a test field}\label{sec:solver-order}

\begin{figure}[t]
    \centering
    \includegraphics[width=\textwidth]{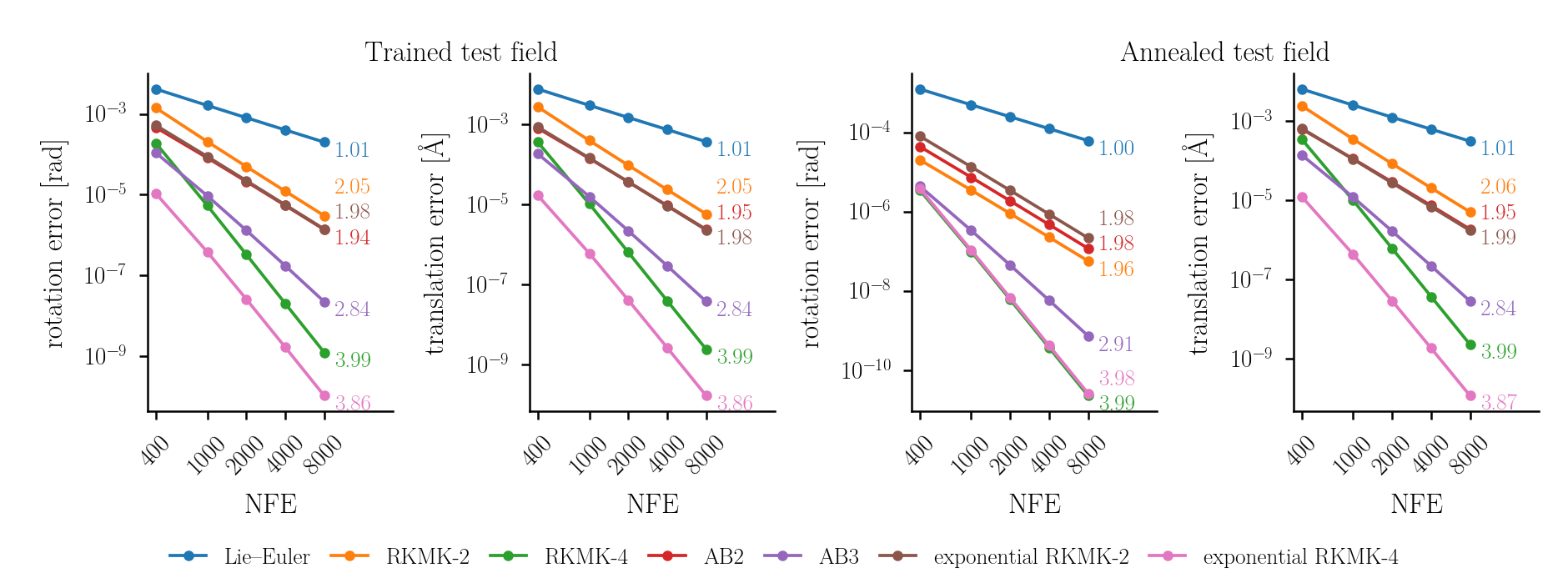}
    \caption{Error of each method on the trained (left two panels) and the annealed (right two panels) test field against the NFE, as the root mean square over the residues of the rotation angle and of the translation distance to the reference solution.
    The number next to each line is minus its slope on the log-log axes.}
    \label{fig:solver-orders}
\end{figure}

We first check the orders of the methods numerically.
As a test problem we take a backbone of eight residues and a field of the same form as the trained field, $v(t,g)=\frac1{1-t}\log\bigl(g^{-1}\hat g(t,g)\bigr)$, where the prediction $\hat g(t,g)$ is a given function of the time and the state instead of the output of a network.
For residue $i$ it has the rotation and the position
\begin{align*}
    \hat R_i &= A_i\exp\bigl(t\,p_i+t^2\,p_i\times e_3+0.3\tanh(x_i)+0.3\,\mathrm{skew}(R_{i+1})\bigr),\\
    \hat x_i &= a_i+\sin(3t)\,q_i+0.3\tanh(x_{i+1})+0.3\,R_ie_3,
\end{align*}
where $A_i\in\mathrm{SO}(3)$ and $p_i,a_i,q_i\in\mathbb R^3$ are drawn at random once, $e_3=(0,0,1)^\top$, $\tanh$ acts on each coordinate, $\mathrm{skew}(R)=\tfrac12(R-R^\top)^\vee$ and the residue index is taken cyclically.
We also run the test on the annealed version of this field, in which the factor $1/(1-t)$ of the rotation equation is replaced by $10$.
On both fields the integration runs from $t=0$ to $t=0.99$.
We measure the error of each method against RKMK-4 with 80000 NFE, which we use in place of the exact solution.
In \cref{fig:solver-orders} the slope of every method is close to its order on both fields.
The slopes confirm that the methods are implemented correctly, but do not predict their ranking at the small NFE used below.
On the trained test field and on the translations of the annealed one, the exponential methods also have a smaller error than the RKMK methods of the same order at the same NFE.
On the rotations of the annealed test field they do not: exponential RKMK-4 has the same error as RKMK-4, and exponential RKMK-2 a larger error than RKMK-2.

\subsection{Distance per prior draw}\label{sec:solver-per-draw}

\begin{figure}[p]
    \centering
    \includegraphics[width=0.93\textwidth]{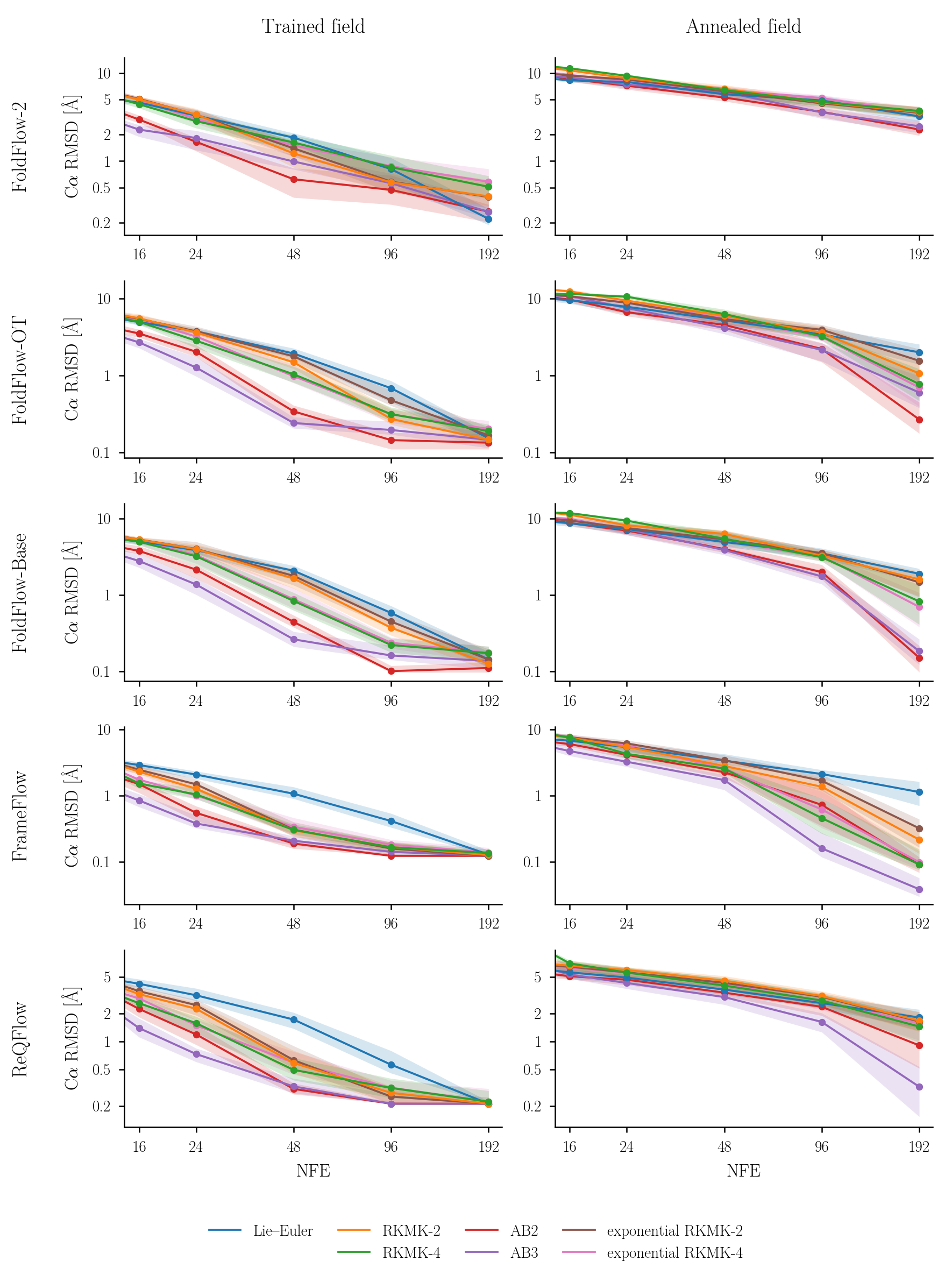}
    \caption{Median over 256 prior draws of the C$\alpha$ RMSD between the sample of each method and the reference sample from the same prior draw, against the NFE, on the trained (left) and the annealed (right) field of each model.
    The reference is the converged sample on the trained fields and RKMK-4 with 1080 NFE on the annealed fields.
    The bands are 95\,\% bootstrap intervals over the draws.
    Budgets below 16 NFE are left out, where the errors are larger still.
    On the trained fields, values below the median distance of the converged samples to RKMK-4 with 1080 NFE, 0.1 to 0.2\,\AA, are drawn at that distance, since the converged samples cannot resolve smaller errors.
    On annealed FoldFlow-2, two solutions with 1080 NFE already end in different structures for about half of the draws, so the error does not approach zero.}
    \label{fig:solver-ca}
\end{figure}

We first compare the methods sample by sample.
\Cref{fig:solver-ca} shows the C$\alpha$ RMSD between the sample of each method and the converged sample from the same prior draw, against the NFE.
On the trained fields, the error of every method falls quickly with the NFE.
At 48 NFE Lie--Euler has the largest error on every trained field, and the multistep methods AB2 and AB3 the smallest.
By 192 NFE all methods are as close to the converged samples as these can resolve, except on FoldFlow-2.
On the annealed fields the error falls much more slowly.
Up to 48 NFE every method is more than one \aa ngstr\"om from the reference on every model, and the methods are hard to tell apart.
The methods separate only at 96 and 192 NFE, where AB2 and AB3 come within a fraction of an \aa ngstr\"om on FoldFlow-OT, FoldFlow-Base, FrameFlow and ReQFlow, while Lie--Euler is still above one.
On FoldFlow-2 no method comes within two \aa ngstr\"om by 192 NFE.
Inference annealing therefore makes the ODE considerably harder to integrate accurately, for every method.
We hypothesise that this is partly due to the uniform grid.
For a fixed prediction, the angle between a rotation and its prediction decays as $e^{-10t}$ on the annealed field and in proportion to $1-t$ on the trained field, so under inference annealing most of the rotational change happens in the first fifth of the integration \citep{barancikova2026signature}, where a uniform grid places only a fifth of its steps.
In addition, the network is evaluated at states in which the rotations are less noisy than the translations, a combination that does not occur in training, and its prediction may be less regular there.

\subsection{Distance between sets}\label{sec:solver-sets}

\begin{figure}[tbp]
    \centering
    \includegraphics[width=\textwidth]{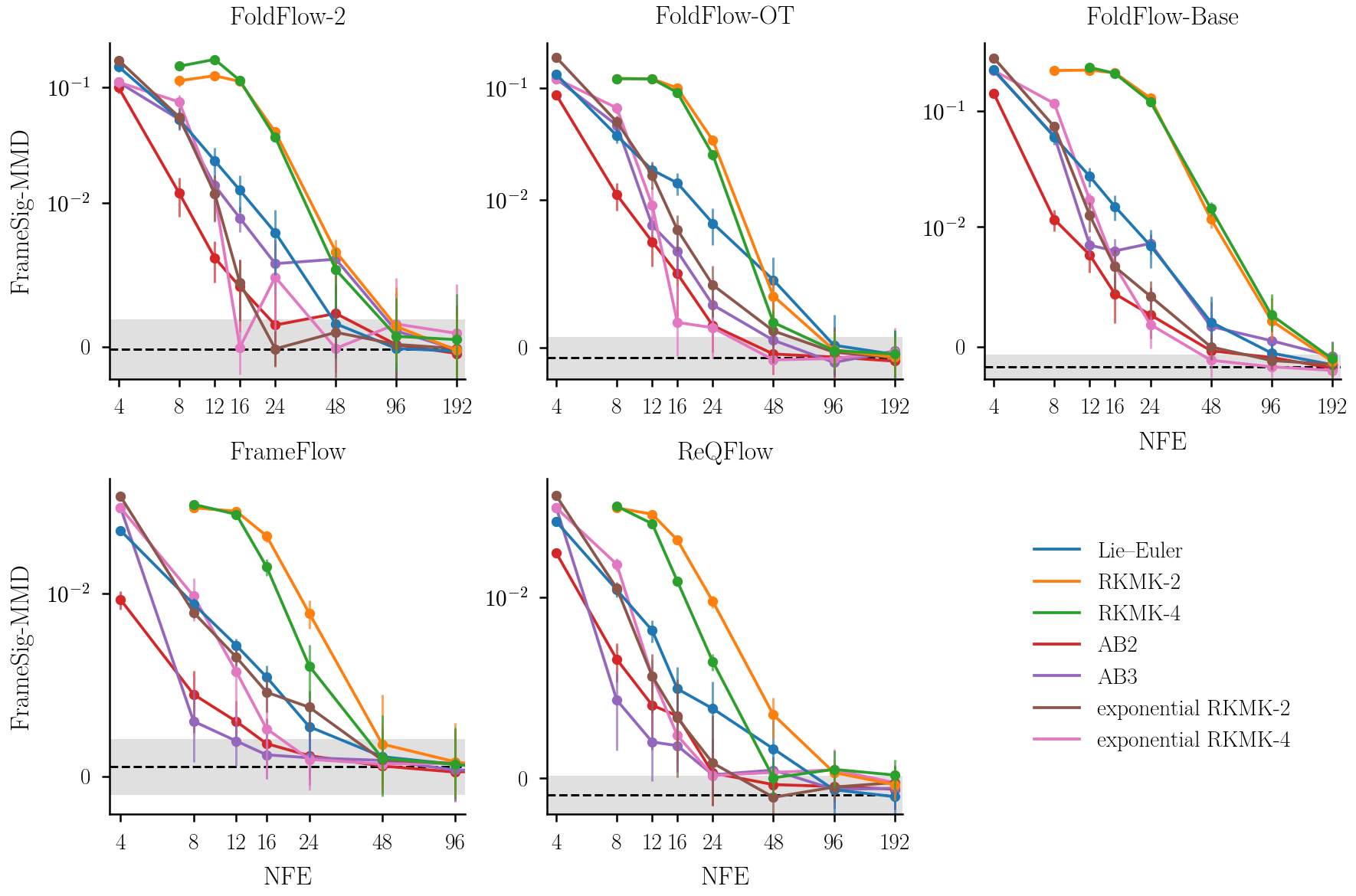}
    \caption{FrameSig-MMD between the set of each method and blocks of converged samples from other prior draws, against the NFE, on the trained field of each model.
    The dashed line is the same quantity for a set of 256 converged samples and the grey band its 95\,\% interval over the blocks, and the bars are 95\,\% intervals.
    The axis is linear inside the grey band and logarithmic above it.
    A missing point is a set with a sample on which the kernel cannot be evaluated at dyadic order 4, either because it overflows or because the scheme returns a value that is not positive.
    This happens only at 16 NFE or fewer, for samples far from a valid backbone, and below the budget at which that method reaches the band.
    Each panel ends one budget after the first at which every method is inside the band.}
    \label{fig:solver-mmd}
\end{figure}

\begin{figure}[tbp]
    \centering
    \includegraphics[width=\textwidth]{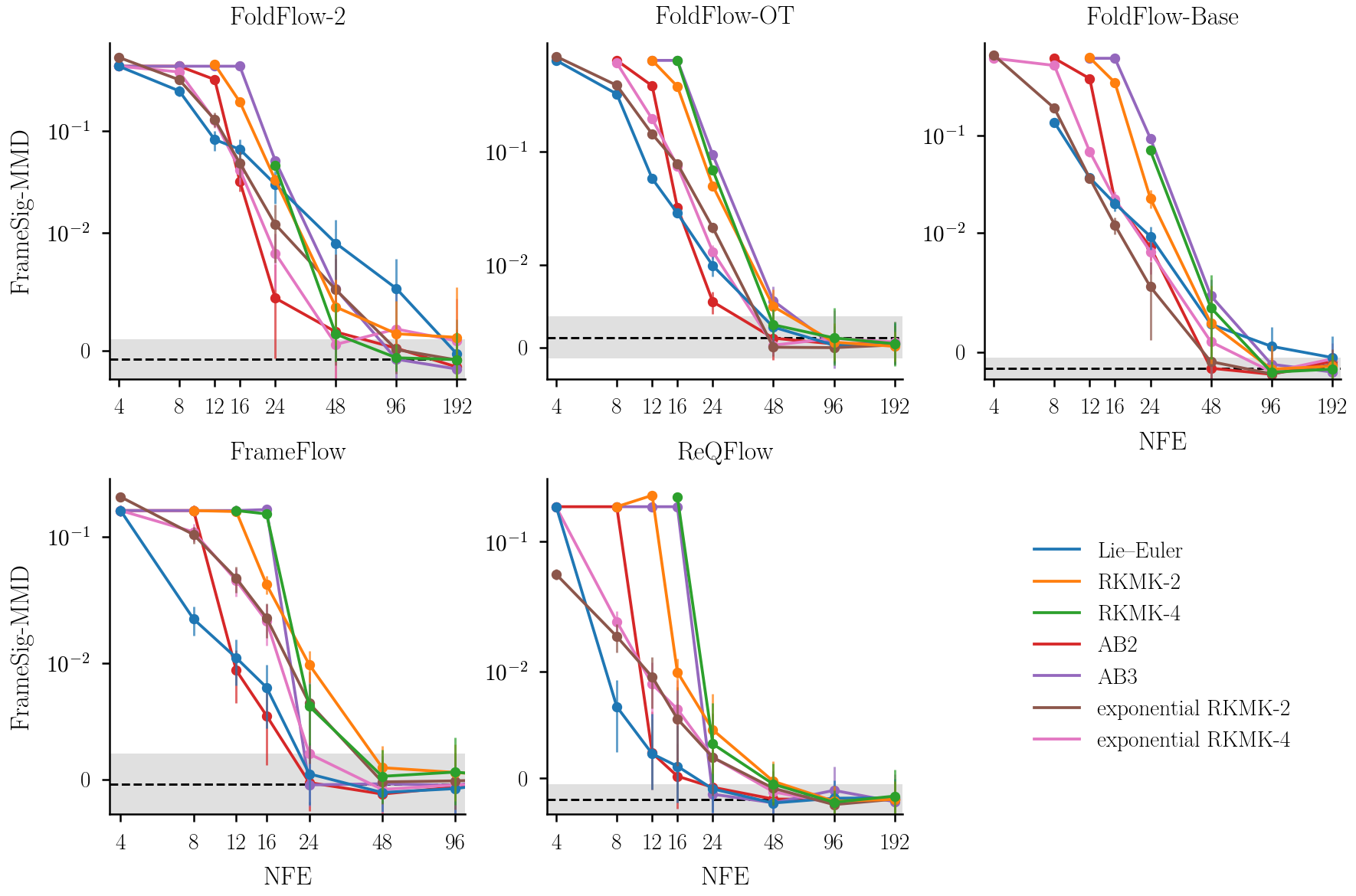}
    \caption{The FrameSig-MMD of \cref{fig:solver-mmd} on the annealed field of each model.}
    \label{fig:solver-mmd-annealed}
\end{figure}

\begin{table}[tbp]
    \caption{Smallest NFE at which the 95\,\% interval of the FrameSig-MMD of each method reaches the grey band of \cref{fig:solver-mmd,fig:solver-mmd-annealed}, on the trained and on the annealed field of each model.
    The trained field in the ReQFlow column is that of QFlow.
    The smallest NFE on each field is in bold, and the second smallest is underlined when a single method attains the smallest.
    The annealed fields of FoldFlow-OT and FoldFlow-Base are left unmarked, since all or most methods tie there.}
    \label{tab:solver-band}
    \centering
    \small
    \begin{tabular}{lrrrrr}
        \toprule
        Method & FoldFlow-2 & FoldFlow-OT & FoldFlow-Base & FrameFlow & ReQFlow\\
        \midrule
        \multicolumn{6}{l}{\emph{Trained field}}\\
        Lie--Euler           & 48 & 96 & 96 & 24 & 96\\
        RKMK-2               & 96 & 96 & 192 & 48 & 96\\
        RKMK-4               & 96 & 96 & 192 & 48 & 48\\
        AB2                  & \textbf{16} & \underline{24} & \textbf{48} & \underline{12} & 24\\
        AB3                  & 96 & 48 & 96 & \textbf{8} & \textbf{12}\\
        Exponential RKMK-2   & \textbf{16} & 48 & \textbf{48} & 48 & \underline{16}\\
        Exponential RKMK-4   & \textbf{16} & \textbf{16} & \textbf{48} & 16 & 24\\
        \midrule
        \multicolumn{6}{l}{\emph{Annealed field}}\\
        Lie--Euler           & 96 & 48 & 96 & \underline{24} & \textbf{12}\\
        RKMK-2               & \underline{48} & 48 & 48 & 48 & 48\\
        RKMK-4               & \underline{48} & 48 & 48 & 48 & 48\\
        AB2                  & \textbf{24} & 48 & 48 & \textbf{16} & \textbf{12}\\
        AB3                  & \underline{48} & 48 & 96 & \underline{24} & 24\\
        Exponential RKMK-2   & \underline{48} & 48 & 48 & \underline{24} & 24\\
        Exponential RKMK-4   & \underline{48} & 48 & 48 & \underline{24} & 24\\
        \bottomrule
    \end{tabular}
\end{table}

We now compare the distribution of the samples of each method with that of the converged samples.
\Cref{fig:solver-mmd} shows the FrameSig-MMD between the set of each method and the converged samples on the trained fields, against the NFE.
The grey band is the $95\,\%$ interval of the FrameSig-MMD between two sets of converged samples, so a set whose FrameSig-MMD lies within the band is as close to the converged samples as another set of converged samples would be.
\Cref{tab:solver-band} lists the smallest NFE at which each method reaches this band, on all ten fields.

On the trained fields, the best higher-order method needs fewer NFE than Lie--Euler to reach the band, on every model.
AB2 and exponential RKMK-4 need the fewest or the second fewest NFE on most models, while AB3 needs the fewest on FrameFlow and ReQFlow and more on the FoldFlow models.
RKMK-2 needs at least as many NFE as Lie--Euler on every trained field, and so does RKMK-4 on every trained field but that of ReQFlow.
The two exponential methods, in contrast, never need more NFE than the RKMK method of the same order, and exponential RKMK-4 needs fewer than RKMK-4 on every trained field.
This supports the motivation of \cref{sec:exponential-methods}, that integrating the linear part exactly also matters for these models.

On the annealed fields the advantage is smaller on most models, and only on FoldFlow-2 is it larger.
AB2 needs the fewest NFE on every annealed field, alone or together with other methods, but on FoldFlow-OT and ReQFlow Lie--Euler reaches the band at the same NFE.
\Cref{fig:solver-mmd-annealed} shows the FrameSig-MMD on the annealed fields, and \cref{fig:solver-paired,fig:solver-fid} in \cref{appendix:solver_measures} show the FrameSig-MMD to the converged samples from the same prior draws and the Protein FID, which ranks the sets of each field much as the FrameSig-MMD does.

On both the trained and the annealed fields, the sets reach the band at an NFE at which the single samples are still far from their converged samples (\cref{fig:solver-ca}), most clearly under inference annealing.
A set can therefore be indistinguishable from the converged samples by FrameSig-MMD at this sample size well before its single samples have converged.

\subsection{Designability under inference annealing}\label{sec:solver-designability}

\begin{figure}[tbp]
    \centering
    \includegraphics[width=\textwidth]{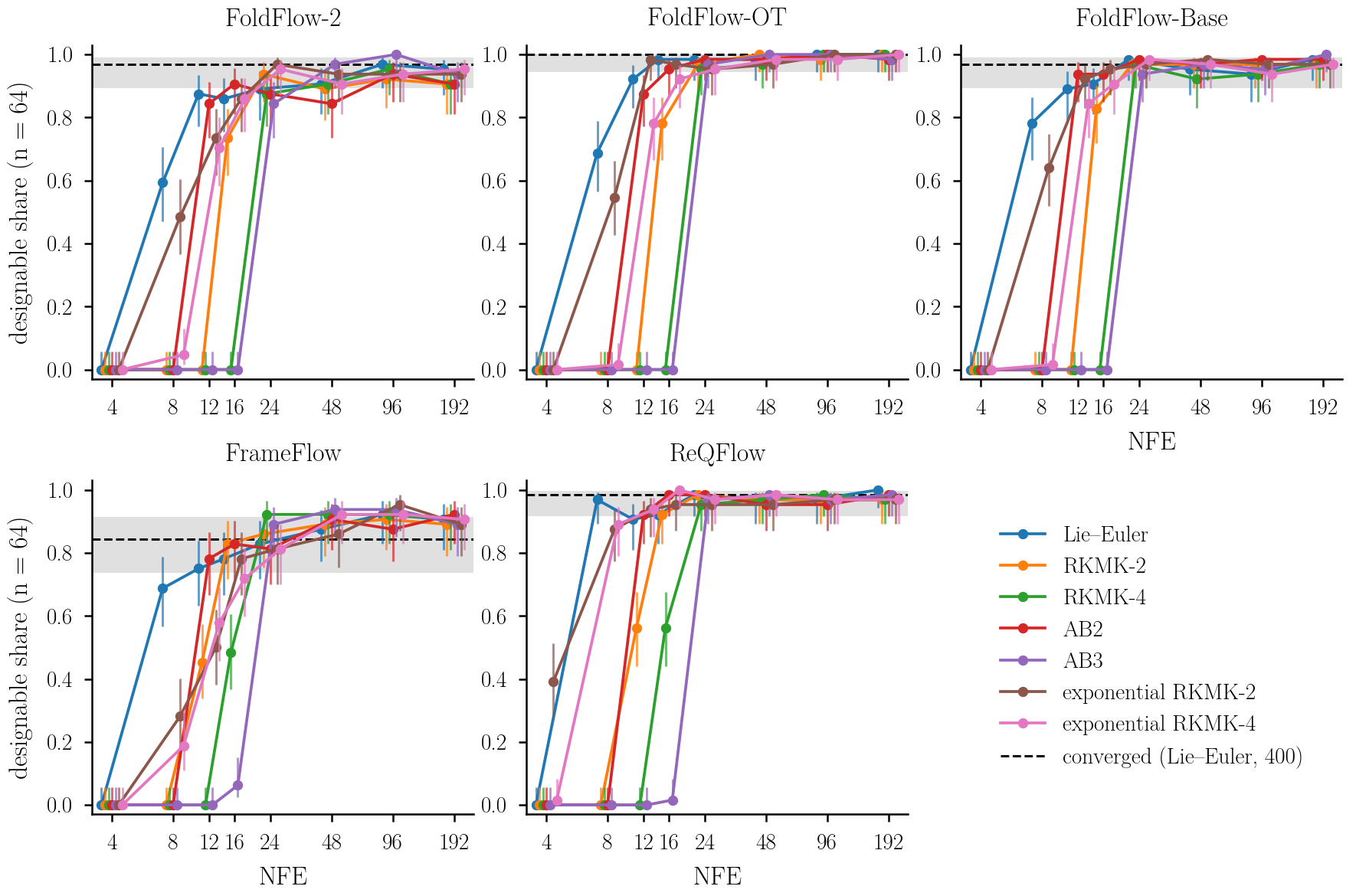}
    \caption{Designable share of each method's set against the NFE, on the annealed field of each model.
    The sets are those of \cref{fig:solver-mmd-annealed}, and the share is taken over the first 64 chains of each set, with 95\,\% Wilson intervals.
    The dashed line is the designable share of the first 64 converged samples and the grey band its 95\,\% Wilson interval.}
    \label{fig:solver-designability}
\end{figure}

Following the literature, we also measure the designable share of the annealed sets, on their first 64 chains, to confirm that the samples of the higher-order solvers converge to designable samples (\cref{fig:solver-designability}).
We do not measure it on the trained fields, where it is low even for the models at the step counts of their released samplers (\cref{tab:solver-sc}).
From 24 NFE on, the 95\,\% interval of every method's designable share overlaps that of the converged samples, on every model, while the FrameSig-MMD of most methods on the FoldFlow models needs 48 NFE or more to reach the converged samples (\cref{tab:solver-band}).
The designable share therefore saturates before the distributional gains of the solvers have, so the gains from higher order solvers are not visible from designability alone.

\FloatBarrier
\section{Discussion and limitations}\label{sec:solver-discussion}

On every trained field, the best higher-order method generates a set as close to the converged samples as another converged set, with fewer function evaluations than Lie--Euler.
AB2 is the most reliable choice, since it is among the best methods on the trained fields and needs the fewest NFE on every annealed field.
The exponential methods need no more NFE than the RKMK methods of the same order on any field.
Among Runge--Kutta methods, those that integrate the linear part of the ODE exactly, as the solvers for Euclidean diffusion models do, should therefore be preferred.
Under inference annealing, which is how these models are sampled in practice, the gain over Lie--Euler is smaller on most models and the single samples converge far more slowly.
The designable share, in contrast, reaches that of the converged samples at 8 to 12 NFE even with Lie--Euler (\cref{fig:solver-designability}), before any method matches their distribution, so it does not show the gains from higher-order solvers.
Higher-order solvers will therefore be most useful once backbone models generate designable samples from their trained fields, without the sampling modification.

We could compare the solvers only with the converged samples of each model and not with real backbones, since the distributions generated by these models still differ substantially from that of the PDB backbones.
We also leave the proof of the orders of the two exponential methods for future work.

\clearpage
\section*{Acknowledgements}
Barbora Barancikova is supported by UK Research and Innovation [UKRI Centre for Doctoral Training in AI for Healthcare grant number EP/S023283/1].

\bibliographystyle{plainnat}
\bibliography{references}

@article{barancikova2026signature,
  title   = {{FrameSig-MMD}: an {SE(3)} signature kernel distributional metric for protein backbones},
  author  = {Barancikova, Barbora and Salvi, Cristopher},
  journal = {arXiv preprint arXiv:2612.31333},
  year    = {2026}
}

@article{munthe1999high,
  title     = {High order {Runge--Kutta} methods on manifolds},
  author    = {Munthe-Kaas, Hans},
  journal   = {Applied Numerical Mathematics},
  volume    = {29},
  number    = {1},
  pages     = {115--127},
  year      = {1999},
  publisher = {Elsevier}
}

@article{munthe1998runge,
  title     = {{Runge--Kutta} methods on {Lie} groups},
  author    = {Munthe-Kaas, Hans},
  journal   = {BIT Numerical Mathematics},
  volume    = {38},
  pages     = {92--111},
  year      = {1998},
  publisher = {Springer}
}

@article{karras2022elucidating,
  title   = {Elucidating the design space of diffusion-based generative models},
  author  = {Karras, Tero and Aittala, Miika and Aila, Timo and Laine, Samuli},
  journal = {Advances in neural information processing systems},
  volume  = {35},
  pages   = {26565--26577},
  year    = {2022}
}

@inproceedings{lipman2023flow,
  title     = {Flow Matching for Generative Modeling},
  author    = {Yaron Lipman and Ricky T. Q. Chen and Heli Ben-Hamu and Maximilian Nickel and Matthew Le},
  booktitle = {The Eleventh International Conference on Learning Representations },
  year      = {2023},
  url       = {https://openreview.net/forum?id=PqvMRDCJT9t}
}

@article{bose2023se,
  title   = {{SE(3)}-stochastic flow matching for protein backbone generation},
  author  = {Bose, Avishek Joey and Akhound-Sadegh, Tara and Huguet, Guillaume and Fatras, Kilian and Rector-Brooks, Jarrid and Liu, Cheng-Hao and Nica, Andrei Cristian and Korablyov, Maksym and Bronstein, Michael and Tong, Alexander},
  journal = {arXiv preprint arXiv:2310.02391},
  year    = {2023}
}

@article{yim2023fast,
  title   = {Fast protein backbone generation with {SE(3)} flow matching},
  author  = {Yim, Jason and Campbell, Andrew and Foong, Andrew YK and Gastegger, Michael and Jim{\'e}nez-Luna, Jos{\'e} and Lewis, Sarah and Satorras, Victor Garcia and Veeling, Bastiaan S and Barzilay, Regina and Jaakkola, Tommi and others},
  journal = {arXiv preprint arXiv:2310.05297},
  year    = {2023}
}

@article{yim2023se,
  title   = {{SE(3)} diffusion model with application to protein backbone generation},
  author  = {Yim, Jason and Trippe, Brian L and De Bortoli, Valentin and Mathieu, Emile and Doucet, Arnaud and Barzilay, Regina and Jaakkola, Tommi},
  journal = {arXiv preprint arXiv:2302.02277},
  year    = {2023}
}

@article{liu2022pseudo,
  title   = {Pseudo numerical methods for diffusion models on manifolds},
  author  = {Liu, Luping and Ren, Yi and Lin, Zhijie and Zhao, Zhou},
  journal = {arXiv preprint arXiv:2202.09778},
  year    = {2022}
}

@article{ren2025fast,
  title   = {Fast solvers for discrete diffusion models: Theory and applications of high-order algorithms},
  author  = {Ren, Yinuo and Chen, Haoxuan and Zhu, Yuchen and Guo, Wei and Chen, Yongxin and Rotskoff, Grant M and Tao, Molei and Ying, Lexing},
  journal = {arXiv preprint arXiv:2502.00234},
  year    = {2025}
}

@article{hochbruck2010exponential,
  title     = {Exponential integrators},
  author    = {Hochbruck, Marlis and Ostermann, Alexander},
  journal   = {Acta Numerica},
  volume    = {19},
  pages     = {209--286},
  year      = {2010},
  publisher = {Cambridge University Press}
}

@inproceedings{chen2023riemannian,
  title     = {{Riemannian} flow matching on general geometries},
  author    = {Chen, Ricky TQ and Lipman, Yaron},
  booktitle = {International Conference on Learning Representations},
  year      = {2024}
}

@article{lee2020path,
  title   = {Path signatures on {Lie} groups},
  author  = {Lee, Darrick and Ghrist, Robert},
  journal = {arXiv preprint arXiv:2007.06633},
  year    = {2020}
}

@article{jumper2021highly,
  title     = {Highly accurate protein structure prediction with {AlphaFold}},
  author    = {Jumper, John and Evans, Richard and Pritzel, Alexander and Green, Tim and Figurnov, Michael and Ronneberger, Olaf and Tunyasuvunakool, Kathryn and Bates, Russ and {\v{Z}}{\'\i}dek, Augustin and Potapenko, Anna and others},
  journal   = {Nature},
  volume    = {596},
  number    = {7873},
  pages     = {583--589},
  year      = {2021},
  publisher = {Nature Publishing Group UK London}
}

@article{kidger2021efficient,
  title   = {Efficient and accurate gradients for neural {SDEs}},
  author  = {Kidger, Patrick and Foster, James and Li, Xuechen and Lyons, Terry},
  journal = {Advances in Neural Information Processing Systems},
  volume  = {34},
  pages   = {18747--18761},
  year    = {2021}
}

@article{zhuang2021mali,
  title   = {{MALI}: A memory efficient and reverse accurate integrator for neural {ODEs}},
  author  = {Zhuang, Juntang and Dvornek, Nicha C and Tatikonda, Sekhar and Duncan, James S},
  journal = {arXiv preprint arXiv:2102.04668},
  year    = {2021}
}

@article{song2020denoising,
  title   = {Denoising diffusion implicit models},
  author  = {Song, Jiaming and Meng, Chenlin and Ermon, Stefano},
  journal = {arXiv preprint arXiv:2010.02502},
  year    = {2020}
}

@inproceedings{wallace2023edict,
  title     = {{EDICT}: Exact diffusion inversion via coupled transformations},
  author    = {Wallace, Bram and Gokul, Akash and Naik, Nikhil},
  booktitle = {Proceedings of the IEEE/CVF Conference on Computer Vision and Pattern Recognition},
  pages     = {22532--22541},
  year      = {2023}
}

@inproceedings{zhang2024exact,
  title        = {Exact diffusion inversion via bidirectional integration approximation},
  author       = {Zhang, Guoqiang and Lewis, Jonathan P and Kleijn, W Bastiaan},
  booktitle    = {European Conference on Computer Vision},
  pages        = {19--36},
  year         = {2024},
  organization = {Springer}
}

@article{wang2024belm,
  title   = {{BELM}: Bidirectional explicit linear multi-step sampler for exact inversion in diffusion models},
  author  = {Wang, Fangyikang and Yin, Hubery and Dong, Yue-Jiang and Zhu, Huminhao and Zhang, Chao and Zhao, Hanbin and Qian, Hui and Li, Chen},
  journal = {Advances in Neural Information Processing Systems},
  volume  = {37},
  pages   = {46118--46159},
  year    = {2024}
}

@article{lu2025dpm,
  title     = {{DPM-Solver++}: Fast solver for guided sampling of diffusion probabilistic models},
  author    = {Lu, Cheng and Zhou, Yuhao and Bao, Fan and Chen, Jianfei and Li, Chongxuan and Zhu, Jun},
  journal   = {Machine Intelligence Research},
  volume    = {22},
  number    = {4},
  pages     = {730--751},
  year      = {2025},
  publisher = {Springer}
}

@article{lu2022dpm,
  title   = {{DPM-Solver}: A fast {ODE} solver for diffusion probabilistic model sampling in around 10 steps},
  author  = {Lu, Cheng and Zhou, Yuhao and Bao, Fan and Chen, Jianfei and Li, Chongxuan and Zhu, Jun},
  journal = {Advances in neural information processing systems},
  volume  = {35},
  pages   = {5775--5787},
  year    = {2022}
}

@inproceedings{jagvaral2024unified,
  title     = {Unified framework for diffusion generative models in {SO(3)}: applications in computer vision and astrophysics},
  author    = {Jagvaral, Yesukhei and Lanusse, Francois and Mandelbaum, Rachel},
  booktitle = {Proceedings of the AAAI Conference on Artificial Intelligence},
  volume    = {38},
  number    = {11},
  pages     = {12754--12762},
  year      = {2024}
}

@article{pannier2024path,
  title   = {A path-dependent {PDE} solver based on signature kernels},
  author  = {Pannier, Alexandre and Salvi, Cristopher},
  journal = {arXiv preprint arXiv:2403.11738},
  year    = {2024}
}

@article{horvath2023optimal,
  title   = {Optimal stopping via distribution regression: a higher rank signature approach},
  author  = {Horvath, Blanka and Lemercier, Maud and Liu, Chong and Lyons, Terry and Salvi, Cristopher},
  journal = {arXiv preprint arXiv:2304.01479},
  year    = {2023}
}

@inproceedings{cochrane2021sk,
  title        = {{SK-Tree}: a systematic malware detection algorithm on streaming trees via the signature kernel},
  author       = {Cochrane, Thomas and Foster, Peter and Chhabra, Varun and Lemercier, Maud and Lyons, Terry and Salvi, Cristopher},
  booktitle    = {2021 IEEE international conference on cyber security and resilience (CSR)},
  pages        = {35--40},
  year         = {2021},
  organization = {IEEE}
}

@inproceedings{arribas2020sig,
  title     = {{Sig-SDEs} model for quantitative finance},
  author    = {Arribas, Imanol Perez and Salvi, Cristopher and Szpruch, Lukasz},
  booktitle = {Proceedings of the First ACM International Conference on AI in Finance},
  pages     = {1--8},
  year      = {2020}
}

@article{salvi2021signature,
  title     = {The Signature Kernel is the solution of a {Goursat} {PDE}},
  author    = {Salvi, Cristopher and Cass, Thomas and Foster, James and Lyons, Terry and Yang, Weixin},
  journal   = {SIAM Journal on Mathematics of Data Science},
  volume    = {3},
  number    = {3},
  pages     = {873--899},
  year      = {2021},
  publisher = {SIAM}
}

@inproceedings{wang2019path,
  title        = {A path signature approach for speech emotion recognition},
  author       = {Wang, Bo and Liakata, Maria and Ni, Hao and Lyons, Terry and Nevado-Holgado, Alejo J and Saunders, Kate},
  booktitle    = {Interspeech 2019},
  pages        = {1661--1665},
  year         = {2019},
  organization = {ISCA}
}

@article{perez2018signature,
  title     = {A signature-based machine learning model for distinguishing bipolar disorder and borderline personality disorder},
  author    = {Perez Arribas, Imanol and Goodwin, Guy M and Geddes, John R and Lyons, Terry and Saunders, Kate EA},
  journal   = {Translational psychiatry},
  volume    = {8},
  number    = {1},
  pages     = {274},
  year      = {2018},
  publisher = {Nature Publishing Group UK London}
}

@article{morrill2020utilization,
  title     = {Utilization of the signature method to identify the early onset of sepsis from multivariate physiological time series in critical care monitoring},
  author    = {Morrill, James H and Kormilitzin, Andrey and Nevado-Holgado, Alejo J and Swaminathan, Sumanth and Howison, Samuel D and Lyons, Terry J},
  journal   = {Critical Care Medicine},
  volume    = {48},
  number    = {10},
  pages     = {e976--e981},
  year      = {2020},
  publisher = {LWW}
}

@incollection{yang2022developing,
  title     = {Developing the path signature methodology and its application to landmark-based human action recognition},
  author    = {Yang, Weixin and Lyons, Terry and Ni, Hao and Schmid, Cordelia and Jin, Lianwen},
  booktitle = {Stochastic Analysis, Filtering, and Stochastic Optimization: A Commemorative Volume to Honor Mark HA Davis's Contributions},
  pages     = {431--464},
  year      = {2022},
  publisher = {Springer}
}

@article{shao2020dimensionless,
  title   = {Dimensionless anomaly detection on multivariate streams with variance norm and path signature},
  author  = {Shao, Zhen and Chan, Ryan Sze-Yin and Cochrane, Thomas and Foster, Peter and Lyons, Terry},
  journal = {arXiv preprint arXiv:2006.03487},
  year    = {2020}
}

@article{kiraly2019kernels,
  title   = {Kernels for Sequentially Ordered Data},
  author  = {Kir{\'a}ly, Franz J. and Oberhauser, Harald},
  journal = {Journal of Machine Learning Research},
  year    = {2019},
  volume  = {20},
  number  = {31},
  pages   = {1--45},
  url     = {http://jmlr.org/papers/v20/16-314.html}
}

@article{liu2022flow,
  title   = {Flow straight and fast: Learning to generate and transfer data with rectified flow},
  author  = {Liu, Xingchao and Gong, Chengyue and Liu, Qiang},
  journal = {arXiv preprint arXiv:2209.03003},
  year    = {2022}
}

@inproceedings{barancikova2025sigdiffusions,
  title     = {{SigDiffusions}: Score-Based Diffusion Models for Time Series via Log-Signature Embeddings},
  author    = {Barancikova, Barbora and Huang, Zhuoyue and Salvi, Cristopher},
  booktitle = {International Conference on Learning Representations},
  year      = {2025}
}

@inproceedings{barancikova2026stable,
  title     = {Stable and Near-Reversible Diffusion {ODE} Solvers for Image Editing},
  author    = {Barancikova, Barbora and Shmelev, Daniil and Salvi, Cristopher},
  booktitle = {ICML 2026 Workshop on Structured Probabilistic Inference and Generative Modeling},
  year      = {2026}
}

@inproceedings{xu2026improving,
  title     = {Improving Function Space Flow Matching with Kernel Optimal Transport},
  author    = {Xu, Fred and Markovich, Thomas and Barancikova, Barbora and Sun, Yizhou},
  booktitle = {Advances in Neural Information Processing Systems},
  year      = {2026}
}

@inproceedings{das2026detecting,
  title     = {Detecting Brain Cancer Progression Through Signatures of Wearable Accelerometry Data},
  author    = {Das, Rishit and Barancikova, Barbora and Williams, Matt},
  booktitle = {NeurIPS 2026 Workshop on Generalization for Time Series in Tight Settings (TS-LIMITS)},
  year      = {2026}
}

@article{gretton2008kernel,
  title   = {A Kernel Two-Sample Test},
  author  = {Gretton, Arthur and Borgwardt, Karsten M. and Rasch, Malte J. and Sch{\"o}lkopf, Bernhard and Smola, Alexander},
  journal = {Journal of Machine Learning Research},
  year    = {2012},
  volume  = {13},
  number  = {25},
  pages   = {723--773},
  url     = {http://jmlr.org/papers/v13/gretton12a.html}
}

@article{sol2018micro,
  title         = {A micro {Lie} theory for state estimation in robotics},
  author        = {Joan Solà and Jeremie Deray and Dinesh Atchuthan},
  year          = {2018},
  journal       = {arXiv preprint arXiv:1812.01537},
  eprint        = {1812.01537v9},
  archiveprefix = {arXiv}
}

@article{iserles2000lie,
  title     = {Lie-group methods},
  volume    = {9},
  issn      = {1474-0508},
  url       = {http://dx.doi.org/10.1017/S0962492900002154},
  doi       = {10.1017/s0962492900002154},
  journal   = {Acta Numerica},
  publisher = {Cambridge University Press (CUP)},
  author    = {Iserles, Arieh and Munthe-Kaas, Hans Z. and Nørsett, Syvert P. and Zanna, Antonella},
  year      = {2000},
  month     = Jan,
  pages     = {215–365}
}

@book{hairer1993solving,
  title     = {Solving Ordinary Differential Equations I: Nonstiff Problems},
  author    = {Hairer, Ernst and N{\o}rsett, Syvert P. and Wanner, Gerhard},
  edition   = {Second},
  series    = {Springer Series in Computational Mathematics},
  volume    = {8},
  publisher = {Springer-Verlag},
  address   = {Berlin/Heidelberg},
  year      = {1993},
  isbn      = {978-3-540-56670-0},
  doi       = {10.1007/978-3-540-78862-1}
}

@article{shmelev2025explicitneural,
  title         = {Explicit and Effectively Symmetric Schemes for neural {SDEs} on {Lie} Groups},
  author        = {Daniil Shmelev and Luke Thompson and Cristopher Salvi},
  year          = {2025},
  journal       = {arXiv preprint arXiv:2509.20599},
  eprint        = {2509.20599v2},
  archiveprefix = {arXiv}
}

@inproceedings{issa2024non,
  series     = {NeurIPS 2023},
  title      = {Non-adversarial training of neural {SDEs} with signature kernel scores},
  url        = {http://dx.doi.org/10.52202/075280-0490},
  doi        = {10.52202/075280-0490},
  booktitle  = {Advances in Neural Information Processing Systems 36},
  publisher  = {Neural Information Processing Systems Foundation, Inc. (NeurIPS)},
  author     = {Issa, Zacharia and Horvath, Blanka and Lemercier, Maud and Salvi, Cristopher},
  year       = {2023},
  pages      = {11102–11126},
  collection = {NeurIPS 2023}
}

@article{zhang2022fast,
  title         = {Fast Sampling of Diffusion Models with Exponential Integrator},
  author        = {Qinsheng Zhang and Yongxin Chen},
  year          = {2022},
  journal       = {arXiv preprint arXiv:2204.13902},
  eprint        = {2204.13902v4},
  archiveprefix = {arXiv}
}

@article{watson2023de,
  title     = {De novo design of protein structure and function with {RFdiffusion}},
  volume    = {620},
  issn      = {1476-4687},
  url       = {http://dx.doi.org/10.1038/s41586-023-06415-8},
  doi       = {10.1038/s41586-023-06415-8},
  number    = {7976},
  journal   = {Nature},
  publisher = {Springer Science and Business Media LLC},
  author    = {Watson, Joseph L. and Juergens, David and Bennett, Nathaniel R. and Trippe, Brian L. and Yim, Jason and Eisenach, Helen E. and Ahern, Woody and Borst, Andrew J. and Ragotte, Robert J. and Milles, Lukas F. and Wicky, Basile I. M. and Hanikel, Nikita and Pellock, Samuel J. and Courbet, Alexis and Sheffler, William and Wang, Jue and Venkatesh, Preetham and Sappington, Isaac and Torres, Susana Vázquez and Lauko, Anna and De Bortoli, Valentin and Mathieu, Emile and Ovchinnikov, Sergey and Barzilay, Regina and Jaakkola, Tommi S. and DiMaio, Frank and Baek, Minkyung and Baker, David},
  year      = {2023},
  month     = jul,
  pages     = {1089–1100}
}

@article{geffner2025proteina,
  title         = {{Proteina}: Scaling Flow-based Protein Structure Generative Models},
  author        = {Tomas Geffner and Kieran Didi and Zuobai Zhang and Danny Reidenbach and Zhonglin Cao and Jason Yim and Mario Geiger and Christian Dallago and Emine Kucukbenli and Arash Vahdat and Karsten Kreis},
  year          = {2025},
  journal       = {arXiv preprint arXiv:2503.00710},
  eprint        = {2503.00710v1},
  archiveprefix = {arXiv}
}

@article{faltings2025protein,
  title         = {Protein {FID}: Improved Evaluation of Protein Structure Generative Models},
  author        = {Felix Faltings and Hannes Stark and Tommi Jaakkola and Regina Barzilay},
  year          = {2025},
  journal       = {arXiv preprint arXiv:2505.08041},
  eprint        = {2505.08041v3},
  archiveprefix = {arXiv}
}

@article{lin2024out,
  title         = {Out of Many, One: Designing and Scaffolding Proteins at the Scale of the Structural Universe with {Genie} 2},
  author        = {Yeqing Lin and Minji Lee and Zhao Zhang and Mohammed AlQuraishi},
  year          = {2024},
  journal       = {arXiv preprint arXiv:2405.15489},
  eprint        = {2405.15489v1},
  archiveprefix = {arXiv}
}

@article{huguet2024sequence,
  title         = {Sequence-Augmented {SE(3)}-Flow Matching For Conditional Protein Backbone Generation},
  author        = {Guillaume Huguet and James Vuckovic and Kilian Fatras and Eric Thibodeau-Laufer and Pablo Lemos and Riashat Islam and Cheng-Hao Liu and Jarrid Rector-Brooks and Tara Akhound-Sadegh and Michael Bronstein and Alexander Tong and Avishek Joey Bose},
  year          = {2024},
  journal       = {arXiv preprint arXiv:2405.20313},
  eprint        = {2405.20313v2},
  archiveprefix = {arXiv}
}

@article{yue2025reqflow,
  title         = {{ReQFlow}: Rectified Quaternion Flow for Efficient and High-Quality Protein Backbone Generation},
  author        = {Angxiao Yue and Zichong Wang and Hongteng Xu},
  year          = {2025},
  journal       = {arXiv preprint arXiv:2502.14637},
  eprint        = {2502.14637v3},
  archiveprefix = {arXiv}
}

@article{dauparas2022robust,
  title     = {Robust deep learning–based protein sequence design using {ProteinMPNN}},
  volume    = {378},
  issn      = {1095-9203},
  url       = {http://dx.doi.org/10.1126/science.add2187},
  doi       = {10.1126/science.add2187},
  number    = {6615},
  journal   = {Science},
  publisher = {American Association for the Advancement of Science (AAAS)},
  author    = {Dauparas, J. and Anishchenko, I. and Bennett, N. and Bai, H. and Ragotte, R. J. and Milles, L. F. and Wicky, B. I. M. and Courbet, A. and de Haas, R. J. and Bethel, N. and Leung, P. J. Y. and Huddy, T. F. and Pellock, S. and Tischer, D. and Chan, F. and Koepnick, B. and Nguyen, H. and Kang, A. and Sankaran, B. and Bera, A. K. and King, N. P. and Baker, D.},
  year      = {2022},
  month     = Oct,
  pages     = {49–56}
}

@article{lin2023evolutionary,
  title     = {Evolutionary-scale prediction of atomic-level protein structure with a language model},
  volume    = {379},
  issn      = {1095-9203},
  url       = {http://dx.doi.org/10.1126/science.ade2574},
  doi       = {10.1126/science.ade2574},
  number    = {6637},
  journal   = {Science},
  publisher = {American Association for the Advancement of Science (AAAS)},
  author    = {Lin, Zeming and Akin, Halil and Rao, Roshan and Hie, Brian and Zhu, Zhongkai and Lu, Wenting and Smetanin, Nikita and Verkuil, Robert and Kabeli, Ori and Shmueli, Yaniv and dos Santos Costa, Allan and Fazel-Zarandi, Maryam and Sercu, Tom and Candido, Salvatore and Rives, Alexander},
  year      = {2023},
  month     = Mar,
  pages     = {1123–1130}
}

@article{cox2002exponential,
  title     = {Exponential Time Differencing for Stiff Systems},
  volume    = {176},
  issn      = {0021-9991},
  url       = {http://dx.doi.org/10.1006/jcph.2002.6995},
  doi       = {10.1006/jcph.2002.6995},
  number    = {2},
  journal   = {Journal of Computational Physics},
  publisher = {Elsevier BV},
  author    = {Cox, S.M. and Matthews, P.C.},
  year      = {2002},
  month     = Mar,
  pages     = {430–455}
}

@article{faltinsen2001multistep,
  title     = {Multistep methods integrating ordinary differential equations on manifolds},
  volume    = {39},
  issn      = {0168-9274},
  url       = {http://dx.doi.org/10.1016/S0168-9274(01)00103-9},
  doi       = {10.1016/s0168-9274(01)00103-9},
  number    = {3-4},
  journal   = {Applied Numerical Mathematics},
  publisher = {Elsevier BV},
  author    = {Faltinsen, Stig and Marthinsen, Arne and Munthe-Kaas, Hans Z.},
  year      = {2001},
  month     = Dec,
  pages     = {349–365}
}

@article{lin2026fast,
  title     = {Fast and Ultra-Capable Protein Design: Advancing the Frontier Through Atomistic {SE(3)}-Equivariance with {Genie} 3},
  url       = {http://dx.doi.org/10.64898/2026.05.01.722168},
  doi       = {10.64898/2026.05.01.722168},
  journal   = {bioRxiv},
  publisher = {openRxiv},
  author    = {Lin, Yeqing and Lee, Minji and Vermani, Aakarsh and Jiang, Ellena and De Cooman, Sebastiaan and Špeťko, Matej and AlQuraishi, Mohammed},
  year      = {2026},
  month     = May
}

@article{stark2025protcomposer,
  title         = {{ProtComposer}: Compositional Protein Structure Generation with {3D} Ellipsoids},
  author        = {Hannes Stark and Bowen Jing and Tomas Geffner and Jason Yim and Tommi Jaakkola and Arash Vahdat and Karsten Kreis},
  year          = {2025},
  journal       = {arXiv preprint arXiv:2503.05025},
  eprint        = {2503.05025v1},
  archiveprefix = {arXiv}
}

@article{chen2025flows,
  title         = {Flows, straight but not so fast: Exploring the design space of Rectified Flows in Protein Design},
  author        = {Junhua Chen and Simon Mathis and Charles Harris and Kieran Didi and Pietro Lio},
  year          = {2025},
  journal       = {arXiv preprint arXiv:2510.24732},
  eprint        = {2510.24732v1},
  archiveprefix = {arXiv}
}

@article{xie2025spid,
  title         = {{SPID}: Distilled Protein Backbone Generation},
  author        = {Liyang Xie and Haoran Zhang and Zhendong Wang and Wesley Tansey and Mingyuan Zhou},
  year          = {2025},
  journal       = {arXiv preprint arXiv:2510.03095},
  eprint        = {2510.03095v4},
  archiveprefix = {arXiv}
}

@article{bai2026se,
  title         = {{SE(3)-MeanFlow}: Few-Step Protein Backbone Generation on {Lie} Groups},
  author        = {Yikun Bai and Binghang Lu and Yikai Liu and Elaheh Akbari and Soheil Kolouri and Linxuan Wang and Ping He and Shuchan Wang and Ruqi Zhang and Guang Lin},
  year          = {2026},
  journal       = {arXiv preprint arXiv:2607.27431},
  eprint        = {2607.27431v4},
  archiveprefix = {arXiv}
}

@article{woo2026riemannian,
  title         = {{Riemannian} {MeanFlow}},
  author        = {Dongyeop Woo and Marta Skreta and Seonghyun Park and Kirill Neklyudov and Sungsoo Ahn},
  year          = {2026},
  journal       = {arXiv preprint arXiv:2602.07744},
  eprint        = {2602.07744v3},
  archiveprefix = {arXiv}
}

@article{gong2025protenix,
  title         = {{Protenix-Mini}: Efficient Structure Predictor via Compact Architecture, Few-Step Diffusion and Switchable {pLM}},
  author        = {Chengyue Gong and Xinshi Chen and Yuxuan Zhang and Yuxuan Song and Hao Zhou and Wenzhi Xiao},
  year          = {2025},
  journal       = {arXiv preprint arXiv:2507.11839},
  eprint        = {2507.11839v1},
  archiveprefix = {arXiv}
}

@article{lewis2025scalable,
  title     = {Scalable emulation of protein equilibrium ensembles with generative deep learning},
  volume    = {389},
  issn      = {1095-9203},
  url       = {http://dx.doi.org/10.1126/science.adv9817},
  doi       = {10.1126/science.adv9817},
  number    = {6761},
  journal   = {Science},
  publisher = {American Association for the Advancement of Science (AAAS)},
  author    = {Lewis, Sarah and Hempel, Tim and Jiménez-Luna, José and Gastegger, Michael and Xie, Yu and Foong, Andrew Y. K. and Satorras, Victor García and Abdin, Osama and Veeling, Bastiaan S. and Zaporozhets, Iryna and Chen, Yaoyi and Yang, Soojung and Foster, Adam E. and Schneuing, Arne and Nigam, Jigyasa and Barbero, Federico and Stimper, Vincent and Campbell, Andrew and Yim, Jason and Lienen, Marten and Shi, Yu and Zheng, Shuxin and Schulz, Hannes and Munir, Usman and Sordillo, Roberto and Tomioka, Ryota and Clementi, Cecilia and Noé, Frank},
  year      = {2025},
  month     = Aug
}

@article{shmelev2025pysiglib,
  title         = {{pySigLib} -- Fast Signature-Based Computations on {CPU} and {GPU}},
  author        = {Daniil Shmelev and Cristopher Salvi},
  year          = {2025},
  journal       = {arXiv preprint arXiv:2509.10613},
  eprint        = {2509.10613v1},
  archiveprefix = {arXiv}
}

@article{enwerem2026equidexflow,
  title         = {{EquiDexFlow}: Contact-Grounded {SE(3)}-Equivariant Dexterous Grasp Generative Flows},
  author        = {Clinton Enwerem and John S. Baras and Calin Belta},
  year          = {2026},
  journal       = {arXiv preprint arXiv:2606.12728},
  eprint        = {2606.12728v2},
  archiveprefix = {arXiv}
}

@article{zhang2026omni,
  title         = {{OMNI-PoseX}: A Fast Vision Model for {6D} Object Pose Estimation in Embodied Tasks},
  author        = {Michael Zhang and Wei Ying and Fangwen Chen and Shifeng Bai and Hanwen Kang},
  year          = {2026},
  journal       = {arXiv preprint arXiv:2604.02759},
  eprint        = {2604.02759v1},
  archiveprefix = {arXiv}
}

@article{tan2025stork,
  title         = {{STORK}: Faster Diffusion And Flow Matching Sampling By Resolving Both Stiffness And Structure-Dependence},
  author        = {Zheng Tan and Weizhen Wang and Andrea L. Bertozzi and Ernest K. Ryu},
  year          = {2025},
  journal       = {arXiv preprint arXiv:2505.24210},
  eprint        = {2505.24210v2},
  archiveprefix = {arXiv}
}

@article{lin2026arex,
  title         = {{AREX}: Affine-Residual Exponential Integrator for Few-Step Sampling in Flow Matching},
  author        = {Shizheng Lin and Soon Hoe Lim and N. Benjamin Erichson},
  year          = {2026},
  journal       = {arXiv preprint arXiv:2610.03483},
  eprint        = {2610.03483v1},
  archiveprefix = {arXiv}
}

@article{roy2026cab,
  title         = {{CAB}: Accelerating Flow and Diffusion Sampling via Rectification and Corrected {Adams--Bashforth}},
  author        = {Anuska Roy and Pravin Nair},
  year          = {2026},
  journal       = {arXiv preprint arXiv:2605.16736},
  eprint        = {2605.16736v2},
  archiveprefix = {arXiv}
}

@article{blasingame2025rex,
  title         = {{Rex}: A Family of Reversible Exponential (Stochastic) {Runge--Kutta} Solvers},
  author        = {Zander W. Blasingame and Chen Liu},
  year          = {2025},
  journal       = {arXiv preprint arXiv:2502.08834},
  eprint        = {2502.08834v5},
  archiveprefix = {arXiv}
}

@article{xie2024sana,
  title         = {{SANA}: Efficient High-Resolution Image Synthesis with Linear Diffusion Transformers},
  author        = {Enze Xie and Junsong Chen and Junyu Chen and Han Cai and Haotian Tang and Yujun Lin and Zhekai Zhang and Muyang Li and Ligeng Zhu and Yao Lu and Song Han},
  year          = {2024},
  journal       = {arXiv preprint arXiv:2410.10629},
  eprint        = {2410.10629v3},
  archiveprefix = {arXiv}
}

\clearpage
\appendix
\section{The derivative of the exponential and the right Jacobian}\label{app:right-jacobian}

Background on Lie groups in the notation used here is given in the appendix of \citet{barancikova2026signature}.
For a scalar function $a$ the derivative of $\exp(a(t))$ is $\dot a(t)\exp(a(t))$, but for a smooth curve $A(t)$ in $\mathfrak g$ the derivative is instead \citep{iserles2000lie}
\[
    \frac{d}{dt}\exp\bigl(A(t)\bigr)
    =
    \exp\bigl(A(t)\bigr)\,
    \mathrm{dexp}_{-A(t)}\bigl(\dot A(t)\bigr),
\]
where, with $\mathrm{ad}_XY:=[X,Y]$ the matrix commutator, $\mathrm{dexp}_X$ is the series
\[
    \mathrm{dexp}_X
    :=
    \sum_{j \geq 0} \frac{1}{(j+1)!}\,\mathrm{ad}_X^{\,j}
    =
    I + \tfrac12\,\mathrm{ad}_X + \tfrac16\,\mathrm{ad}_X^{2} + \cdots.
\]
If $A(t)$ and $\dot A(t)$ commute, every term with $\mathrm{ad}$ vanishes and the scalar rule is recovered.
The linear map $\mathrm{dexp}_X$ is invertible for $X$ near $0$.
Its inverse is the series whose coefficients are the Bernoulli numbers $B_j$, in the convention $B_1=-\tfrac12$,
\[
    \mathrm{dexp}_X^{-1}
    =
    \sum_{j \geq 0} \frac{B_j}{j!}\,\mathrm{ad}_X^{\,j}
    =
    I - \tfrac12\,\mathrm{ad}_X + \tfrac1{12}\,\mathrm{ad}_X^{2} - \cdots.
\]

The ODE solver of \cref{sec:odes-lie-groups} requires $\mathrm{dexp}^{-1}$, which on $\mathrm{SO}(3)$ can be computed through the right Jacobian.
The \emph{right Jacobian} of $\mathrm{SO}(3)$ and its inverse are the matrices \citep{sol2018micro}
\[
J_r(\theta)
=
I_3
-\frac{1-\cos\phi}{\phi^2}[\theta]_\times
+\frac{\phi-\sin\phi}{\phi^3}[\theta]_\times^2,
\]
\[
J_r(\theta)^{-1}
=
I_3
+\frac12[\theta]_\times
+\left(
\frac{1}{\phi^2}
-\frac{1+\cos\phi}{2\phi\sin\phi}
\right)[\theta]_\times^2.
\]
The right Jacobian is commonly used in robotics for state estimation, where it propagates small perturbations and their uncertainty through the exponential map \citep{sol2018micro}.
To relate $J_r$ to $\mathrm{dexp}^{-1}$, note that when the coordinates $\theta$ are perturbed by a small $\delta\in\mathbb R^3$, the exponential changes by a factor on the right,
\[
    \exp(\theta + \delta)
    =
    \exp(\theta)\,\exp\bigl(J_r(\theta)\,\delta\bigr)
    + O(\|\delta\|^2).
\]
Setting $A(t)=(\theta+t\delta)^\wedge$ in the derivative of $\exp$ above and comparing with this expansion results in
\[
    \mathrm{dexp}_{-\theta^\wedge}\,\delta^\wedge
    =
    \bigl(J_r(\theta)\,\delta\bigr)^\wedge,
\]
and inverting both sides gives
\[
    J_r(\theta)^{-1}\,\delta
    =
    \Bigl(\mathrm{dexp}^{-1}_{-\theta^\wedge}\,\delta^\wedge\Bigr)^{\vee}.
\]
On $\mathfrak{so}(3)$ the series for $\mathrm{dexp}^{-1}$ therefore has a closed form, and does not need to be truncated.

\FloatBarrier
\section{Numerical solvers for ODEs and for diffusion models}\label{app:ode-solvers}

We recall the classical one-step and multistep methods, and how they are used to sample from Euclidean diffusion models.

A one-step method for an ODE $y' = f(t, y)$ advances the numerical solution $y_n \approx y(t_n)$ by a step of size $h$ through an increment function $\Phi_h$,
\begin{equation}\label{eq:one_step}
    y_{n+1} = y_n + h\, \Phi_h(t_n, y_n).
\end{equation}
Explicit Euler has $\Phi_h(t_n, y_n) = f(t_n, y_n)$.
The \emph{local error} of a method is the difference between one step started from the exact solution $y(t_n)$ and the exact solution $y(t_n + h)$.
A method is of order $p$ when its local error is $O(h^{p+1})$ as $h \to 0$.
Integrating over the whole time interval takes about $T/h$ steps, so for a Lipschitz $f$ the error at the end of the integration is $O(h^p)$ \citep{hairer1993solving}.
Halving the step size of a method of order $p$ therefore divides the final error by about $2^p$, and explicit Euler has order one.
Runge--Kutta methods are the one-step methods whose $\Phi_h$ combines several evaluations of $f$ within the step.
The method \eqref{eq:one_step} is an $s$-stage Runge--Kutta method if it can be written in the form
\begin{align*}
    y_{n+1} &= y_n + h \sum_{i=1}^s b_i k_i,\\
    k_i &= f\left(t_n + c_i h, \, y_n + h\sum_{j=1}^{s} a_{ij} k_j\right), \quad i=1,\ldots,s,
\end{align*}
with coefficient matrix $A = (a_{ij})_{1 \leq i,j \leq s}$, weights $b = (b_i)_{1 \leq i \leq s}$ and nodes $c = (c_i)_{1 \leq i \leq s}$.
The \emph{Butcher tableau} of the scheme collects these coefficients,
\[
\begin{array}{c|cccc}
c_1 & a_{11} & a_{12} & \cdots & a_{1s}\\
c_2 & a_{21} & a_{22} & \cdots & a_{2s}\\
\vdots & \vdots & \vdots & \ddots & \vdots\\
c_s & a_{s1} & a_{s2} & \cdots & a_{ss}\\
\hline
& b_1 & b_2 & \cdots & b_s
\end{array}
\]
An explicit scheme has $a_{ij} = 0$ for all $i \leq j$, so each stage uses only the earlier ones and the tableau is
\[
\begin{array}{c|ccccc}
0 &&&&&\\
c_2 & a_{21} &&&&\\
c_3 & a_{31} & a_{32} &&&\\
\vdots & \vdots & \vdots & \ddots &&\\
c_s & a_{s1} & a_{s2} & \cdots & a_{s,s-1} &\\
\hline
& b_1 & b_2 & \cdots & b_{s-1} & b_s
\end{array}
\]
Heun's method, for example, is a Runge--Kutta method of order two with two evaluations.

Linear multistep methods instead reuse the evaluations of $f$ from earlier steps.
The explicit Adams methods, which are the multistep methods used by the diffusion solvers below, take with a constant step size $h$ the form
\[
    y_{n+1} = y_n + h \sum_{j=0}^{k-1} \gamma_j\, f(t_{n-j}, y_{n-j}).
\]
The weights $\gamma_j$ depend on $k$.
For $k = 2$ we have $y_{n+1} = y_n + h\big(\tfrac{3}{2} f(t_n, y_n) - \tfrac{1}{2} f(t_{n-1}, y_{n-1})\big)$.
A $k$-step Adams method has order $k$ and needs only one new evaluation of $f$ per step, while an explicit Runge--Kutta method of order $p$ needs at least $p$ evaluations per step.
The first $k - 1$ steps have no earlier evaluations to reuse, so they are taken with a one-step method.

A diffusion model perturbs a data sample $x_0$ to $x_t=\alpha_tx_0+\sigma_t\varepsilon$, with a schedule $(\alpha_t,\sigma_t)$ and $\varepsilon\sim\mathcal N(0,I)$, and trains a network $\epsilon_\theta(x_t,t)$ to predict the noise $\varepsilon$.
For the variance-preserving schedule, a sample is generated by solving the \emph{diffusion ODE} \citep{lu2022dpm}
\[
    \frac{dx_t}{dt} = \frac{d\log\alpha_t}{dt}\left(x_t - \frac{\epsilon_\theta(x_t, t)}{\sigma_t}\right)
\]
from a draw of the prior at $t=T$ down to $t=0$.
A large body of literature studies the choice of numerical solver for the probability-flow ODE and its effect on the quality of the generated samples \citep[e.g.][]{lu2022dpm, zhang2022fast, liu2022pseudo, karras2022elucidating}.
Good solvers are of interest because each network evaluation is expensive, and reducing the number of steps along the trajectory is the simplest way to reduce sampling time.
The diffusion ODE above is also special in that it is \emph{semilinear}, i.e. its right-hand side
\[
    \frac{dx_t}{dt} = \frac{d\log\alpha_t}{dt}\, x_t - \frac{d\log\alpha_t}{dt}\,\frac{\epsilon_\theta(x_t, t)}{\sigma_t}
\]
is the sum of a linear part, which is known exactly, and a non-linear part, which contains the network.
Diffusion solvers are usually set up so that they integrate the linear part exactly.
The integrating factor $1/\alpha_t$ removes the linear part, and with $\bar x:=x_t/\alpha_t$ and $\bar\sigma:=\sigma_t/\alpha_t$ the result is the ODE $d\bar x/d\bar\sigma=\bar\epsilon_\theta(\bar x,\bar\sigma)$, where $\bar\epsilon_\theta(\bar x,\bar\sigma):=\epsilon_\theta(\alpha_t\bar x,t)$.
Between two noise levels $\bar\sigma$ and $\bar\sigma'$ the solution is then $\bar x(\bar\sigma') = \bar x(\bar\sigma) + \int_{\bar\sigma}^{\bar\sigma'} \bar\epsilon_\theta(\bar x(s), s)\, ds$.
In practice, diffusion solvers are almost always solvers known from numerical analysis, applied to a chosen parametrisation of the ODE and discretised in a chosen time variable.

DDIM \citep{song2020denoising} is explicit Euler applied to this ODE in the time $\bar\sigma$, which evaluates the integrand above at the start of each step.

DPM-Solver \citep{lu2022dpm} also uses the integrating factor, so the linear part is solved exactly, and then approximates the integral that remains.
It takes the half-logSNR $\lambda = -\log\bar\sigma$ as the time variable and expands the network term in this integral in a Taylor series in $\lambda$.
The integrals of the resulting powers of $\lambda$ against the weight $e^{-\lambda}$, which comes from $d\bar\sigma = -e^{-\lambda}\, d\lambda$, have a closed form.
A method that solves the linear part exactly and approximates only this integral is called an \emph{exponential integrator}.
The higher-order variants of DPM-Solver evaluate the network at intermediate times within the step, as a Runge--Kutta method does, and at first order DPM-Solver is DDIM.
DPM-Solver++ \citep{lu2025dpm} does the same with the data prediction $x_\theta:=(x_t-\sigma_t\epsilon_\theta)/\alpha_t$, for which the integrating factor is $1/\sigma_t$ instead of $1/\alpha_t$.
It also has a multistep variant, which reuses earlier evaluations as an Adams method does.
EDM \citep{karras2022elucidating} uses the noise level $\sigma(t) = t$ and does not rescale the state, so its ODE is the one above written with the data prediction.
Its sampler integrates this ODE with Heun's method.

PNDM \citep{liu2022pseudo} is the four-step Adams method applied to the DDIM step, which keeps the DDIM update and replaces its single network evaluation by the Adams combination of the last four evaluations.
DEIS \citep{zhang2022fast} is a multistep exponential integrator, which approximates the integral above by extrapolating the network term polynomially from earlier evaluations, as an Adams method does.

For a flow matching model with the interpolant $x_t=tx_1+(1-t)\varepsilon$ between a data sample $x_1$ and noise $\varepsilon$, the velocity along a path is $(x_1-x_t)/(1-t)$, so with a network $x_\theta(x_t,t)$ that predicts the data the ODE is
\[
    \frac{dx_t}{dt} = \frac1{1-t}\bigl(x_\theta(x_t,t) - x_t\bigr),
\]
which is again the sum of a linear part and a part that contains the network.
The trained field of \cref{sec:backbone_models} has this form on the product group, and the exponential methods of \cref{sec:exponential-methods} integrate its linear part exactly.

The choice of solver matters beyond the number of network evaluations as well.
Higher-order solvers have been designed for discrete diffusion models \citep{ren2025fast}, and reversible solvers for inverting a diffusion model exactly or nearly exactly, as needed in image editing \citep{wallace2023edict, zhang2024exact, wang2024belm, blasingame2025rex, barancikova2026stable}.
Reversible solvers are also used to train neural differential equations with memory-efficient gradients \citep{zhuang2021mali, kidger2021efficient}, including neural SDEs on Lie groups \citep{shmelev2025explicitneural}, which is the setting closest to the Lie group integrators studied here.

\FloatBarrier
\section{Path signatures and the signature kernel}\label{app:signatures}

We briefly recall the objects on which FrameSig-MMD (\cref{sec:mmd}) is built.
The \emph{signature} of a path $x:[0,1]\to\mathbb R^d$ of bounded variation is the sequence of its iterated integrals,
\[
    S(x) = \bigl(1,\,S^1(x),\,S^2(x),\,\dots\bigr),
    \qquad
    S^k(x) = \int_{0<t_1<\dots<t_k<1} dx_{t_1}\otimes\dots\otimes dx_{t_k}\;\in\;(\mathbb R^d)^{\otimes k}.
\]
The first level is the increment $x_1-x_0$, and the higher levels record the order in which the coordinates of the path move.
Signature methods have accordingly been used in many areas of machine learning, including generative modelling \citep{barancikova2025sigdiffusions, issa2024non, xu2026improving}, clinical data \citep{perez2018signature, morrill2020utilization, das2026detecting}, action and speech recognition \citep{yang2022developing, wang2019path}, malware and anomaly detection \citep{cochrane2021sk, shao2020dimensionless} and finance \citep{arribas2020sig, horvath2023optimal, pannier2024path}.

The \emph{signature kernel} of two paths is the inner product of their signatures, $k(x,y)=\sum_{k\geq0}\langle S^k(x),S^k(y)\rangle$ \citep{kiraly2019kernels}.
It can be computed without truncating the signature, since for differentiable paths $k(x,y)=u(1,1)$, where $u$ solves the Goursat problem \citep{salvi2021signature}
\[
    \frac{\partial^2u}{\partial s\,\partial t}(s,t) = \langle\dot x_s,\dot y_t\rangle\,u(s,t),
    \qquad
    u(0,\cdot)=u(\cdot,0)=1.
\]
We solve it with the finite-difference scheme of \citet{salvi2021signature}, whose grid has one cell per pair of increments; at dyadic order $m$ each cell is split into $2^m\times2^m$ cells, which lowers the discretisation error.
For the solver samples we use dyadic order 3, raised to 4 for a sample on which order 3 fails, since the sets at low NFE include chains far from a valid backbone.
With a kernel on paths, two distributions $P$ and $Q$ of paths are compared by the maximum mean discrepancy \citep{gretton2008kernel},
\[
    \mathrm{MMD}^2(P,Q)
    =
    \mathbb E\,k(x,x') - 2\,\mathbb E\,k(x,y) + \mathbb E\,k(y,y'),
    \qquad x,x'\sim P,\quad y,y'\sim Q,
\]
which is estimated from two sets of samples.

For a path $g_t$ in a Lie group, the iterated integrals are taken of its left-trivialised velocity $g_t^{-1}\dot g_t$, which is a path in the Lie algebra \citep{lee2020path}.
This velocity does not change when the whole path is multiplied from the left by a fixed element of the group, so neither does the signature.
FrameSig-MMD applies this construction to the path of residue frames of a backbone in $\mathrm{SE}(3)$.

\FloatBarrier
\section{Additional results}\label{appendix:solver_measures}

\begin{figure}[p]
    \centering
    \includegraphics[width=\textwidth,height=0.86\textheight,keepaspectratio]{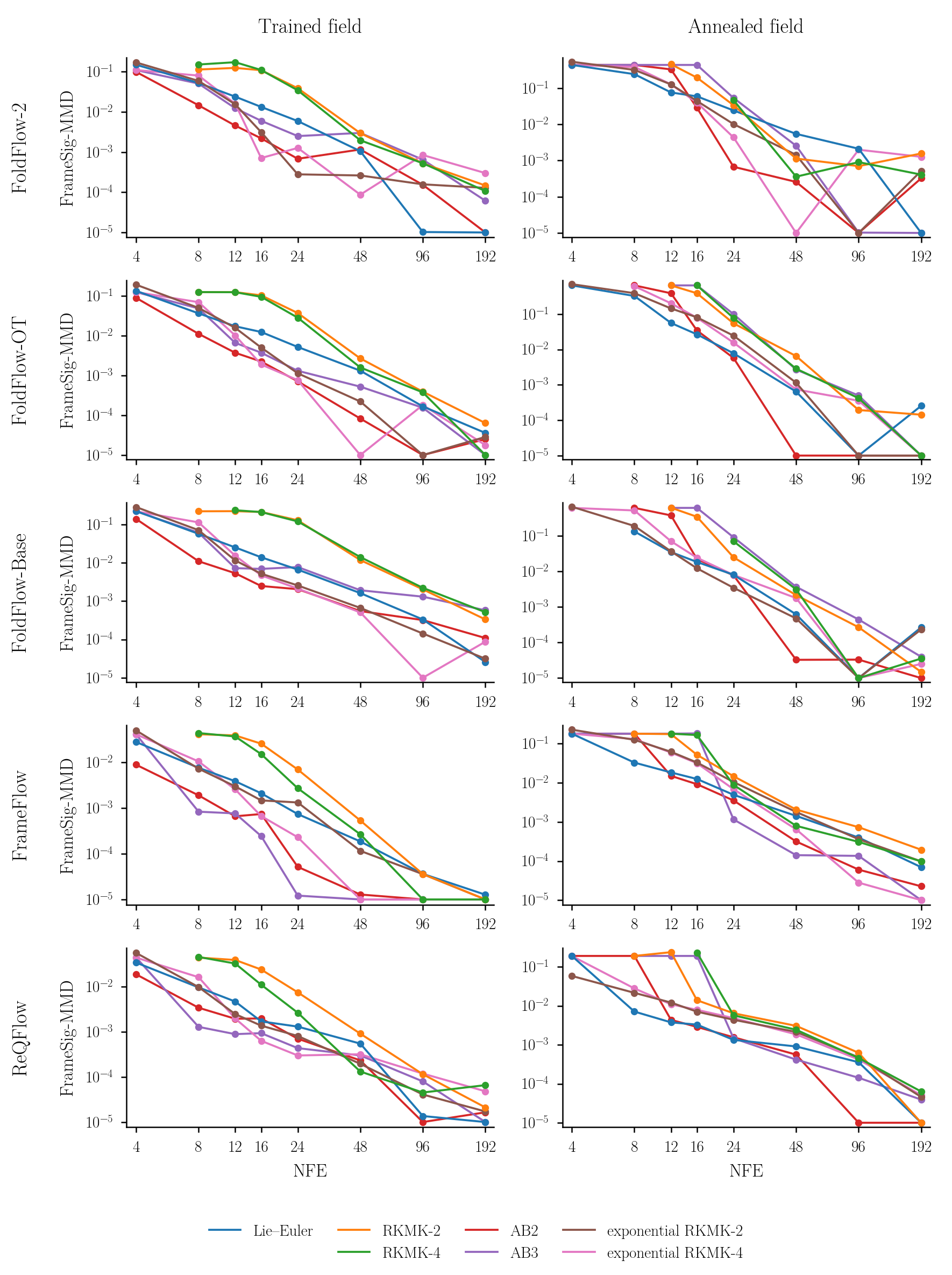}
    \caption{FrameSig-MMD between each method's set and the converged samples of the same 256 prior draws, with the pairs from one draw left out of the cross term, against the NFE, with the methods and the settings of \cref{fig:solver-mmd}.
    Values at or below $10^{-5}$ are drawn at $10^{-5}$.
    A missing point is a set with a sample on which the kernel cannot be evaluated at dyadic order 4, either because it overflows or because the scheme returns a value that is not positive.
    This happens only at 16 NFE or fewer, for samples far from a valid backbone.}
    \label{fig:solver-paired}
\end{figure}

\begin{figure}[p]
    \centering
    \includegraphics[width=\textwidth,height=0.86\textheight,keepaspectratio]{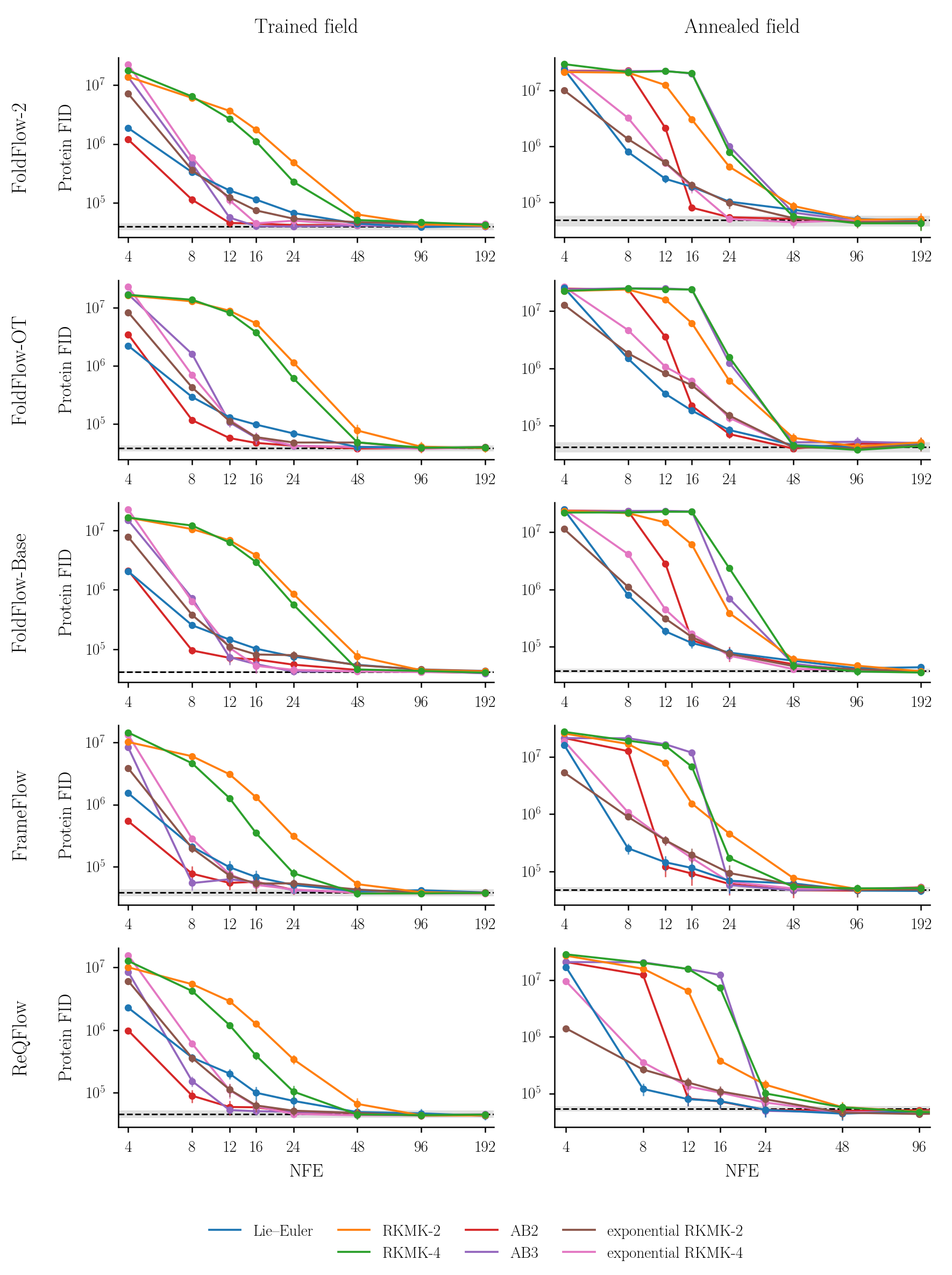}
    \caption{Protein FID of each method's set to blocks of the converged set's other prior draws, against the NFE, with the methods and the settings of \cref{fig:solver-mmd}.
    The dashed line is the same quantity for the converged set's own first 256 draws and the grey band its 95\,\% interval over the blocks, and the bars are the 95\,\% interval of each point.
    Over the sets of one field, the Spearman correlation between the Protein FID and the FrameSig-MMD of \cref{fig:solver-mmd,fig:solver-mmd-annealed} is 0.87 to 0.97.}
    \label{fig:solver-fid}
\end{figure}

\Cref{fig:solver-paired} shows the FrameSig-MMD to the converged samples of the same prior draws.
\Cref{fig:solver-fid} shows the Protein FID of the solver comparison.

\end{document}